\pdfoutput=1
\documentclass[11pt]{article}
\usepackage[preprint]{acl}

\usepackage{times}
\usepackage{latexsym}
\usepackage[T1]{fontenc}
\usepackage[utf8]{inputenc}
\usepackage{microtype}
\usepackage{inconsolata}
\usepackage{graphicx}
\usepackage{booktabs}
\usepackage{multirow}
\usepackage{amssymb}
\usepackage{pifont}
\usepackage{colortbl}
\usepackage{multicol}
\usepackage{soul}

\definecolor{bandgray}{HTML}{ECEFF3}
\definecolor{heat1}{HTML}{F4F8FD}
\definecolor{heat2}{HTML}{E5EEFA}
\definecolor{heat3}{HTML}{D2E2F6}
\definecolor{heat4}{HTML}{BBD3F0}
\definecolor{heat5}{HTML}{9EC0E8}
\definecolor{gain1}{HTML}{E1F3E6}
\definecolor{gain2}{HTML}{BCE3C7}
\providecommand{\yes}{\checkmark}
\definecolor{ink}{HTML}{1C435D}
\definecolor{sea}{HTML}{096D6A}
\definecolor{wash}{HTML}{E9F3F5}
\definecolor{light}{HTML}{F1F4F7}
\newcommand{\bench}{\textsc{AVLecSumm}}
\def\dropplus+#1\relax{#1}
\newcommand{\mg}[1]{\expandafter\dropplus#1\relax}

\newcommand{\vfItems}{1{,}038}
\newcommand{\vfLectures}{395}
\newcommand{\vfHours}{231.9}
\newcommand{\vfPlannedGainFig}{+4.5}
\newcommand{\vfPlannedGainFigCI}{[+3.9, +5.2]}
\newcommand{\vfPlannedGainPickCI}{[$-$0.6, +0.7]}
\newcommand{\vfPlannedVsAsrText}{+7.8}
\newcommand{\vfPlannedVsAsrTextCI}{[+5.3, +10.2]}
\newcommand{\vfPlannedVsAsr}{+4.2}
\newcommand{\vfPlannedVsAsrCI}{[+1.7, +6.7]}
\newcommand{\vfDirectGainFig}{+5.1}
\newcommand{\vfDirectGainFigCI}{[+4.5, +5.8]}
\newcommand{\vfDirectGainPickCI}{[$-$1.0, +0.5]}
\newcommand{\vfDirectVsAsrText}{+3.6}
\newcommand{\vfDirectVsAsrTextCI}{[+1.2, +6.0]}
\newcommand{\vfDirectVsAsr}{+0.7}
\newcommand{\vfDirectVsAsrCI}{[$-$1.9, +3.2]}
\newcommand{\vfMeanMinAll}{35.2}
\newcommand{\vfBestJF}{47.8}
\newcommand{\vfShortcutMin}{12.9}
\newcommand{\vfShortcutMax}{18.7}

\newcommand{\vfaPDJF}{+3.6}
\newcommand{\vfaPDJFCI}{[+2.4, +4.7]}
\newcommand{\vfaOGAudioOmni}{53.4}
\newcommand{\vfaNemoAudioEn}{48.2}
\newcommand{\vfaNemoAudioKo}{9.3}

\newcommand{\dsLecEn}{235}
\newcommand{\dsLecKo}{160}
\newcommand{\dsMain}{638}

\newcommand{\ocBlindKey}{21.2}
\newcommand{\ocBlindDetail}{6.7}
\newcommand{\ocLongKey}{28.1}
\newcommand{\ocLongDetail}{6.5}
\newcommand{\ocMixedShareDetail}{36.0}
\newcommand{\ocMixedShareKey}{1.7}
\newcommand{\ocImpNoShortRaw}{17.3}
\newcommand{\ocImpRaw}{23.2}
\newcommand{\ocImpStd}{14.5}
\newcommand{\ocImpStdCI}{[8.5, 20.5]}
\newcommand{\ocImpStdNoShort}{4.9}
\newcommand{\ocImpStdNoShortCI}{[$-$0.9, 10.7]}
\newcommand{\ocBlindMixed}{3.0}
\newcommand{\ocLossRaw}{$-$1.7}
\newcommand{\ocLossRawCI}{[$-$4.7, 1.4]}
\newcommand{\ocLossStd}{$-$5.6}
\newcommand{\ocLossStdCI}{[$-$10.4, $-$0.5]}
\newcommand{\ocLossStdNoShort}{$-$8.3}
\newcommand{\ocLossStdNoShortCI}{[$-$13.2, $-$3.6]}
\newcommand{\ocGainTotal}{4.5}
\newcommand{\ocNewWrong}{2,772}
\newcommand{\ocNewTotal}{3,981}
\newcommand{\ocNewWrongPct}{70}
\newcommand{\ocAbstText}{45.7}
\newcommand{\ocAbstSel}{31.0}
\newcommand{\ocAbstUni}{31.5}
\newcommand{\ocGainAbst}{4.4}
\newcommand{\ocGainAns}{0.1}
\newcommand{\ocNewAudio}{32.0}
\newcommand{\ocNewVisText}{49.3}
\newcommand{\ocNewVisPic}{35.2}
\newcommand{\ocNewMixed}{14.1}
\newcommand{\ocKappaNeed}{0.76}
\newcommand{\ocKappaImp}{0.51}
\newcommand{\ocNonEitherAgree}{39}
\newcommand{\ocNonEitherN}{46}
\newcommand{\ocAnnScreenN}{33}
\newcommand{\ocAnnSpeechN}{12}
\newcommand{\ocAnnGainScreen}{15.0}
\newcommand{\ocAnnGainScreenCI}{[8.9, 21.8]}
\newcommand{\ocAnnGainSpeech}{2.7}
\newcommand{\ocAnnGainSpeechCI}{[0.3, 6.5]}
\newcommand{\ocAnnGainDiff}{12.4}
\newcommand{\ocAnnGainDiffCI}{[5.2, 19.6]}
\newcommand{\ocFlagOwn}{8.0}
\newcommand{\ocOkOwn}{36.1}
\newcommand{\ocFlagVideo}{10.7}
\newcommand{\ocOkVideo}{49.9}
\newcommand{\ocGainNoFlag}{4.5}
\newcommand{\ocAnnAVSpeech}{+16.0}
\newcommand{\ocAnnAVSpeechCI}{[$-$3.0, +37.8]}
\newcommand{\ocPoolSpeechN}{46}
\newcommand{\ocPoolScreenN}{77}
\newcommand{\ocPoolAVSpeech}{+12.8}
\newcommand{\ocPoolAVSpeechCI}{[+4.6, +21.7]}
\newcommand{\ocPoolAVScreen}{$-$6.6}
\newcommand{\ocPoolAVScreenCI}{[$-$11.1, $-$2.4]}
\newcommand{\ocPoolPairSpeech}{$-$1.7}
\newcommand{\ocPoolPairSpeechCI}{[$-$15.0, +11.8]}
\newcommand{\ocPoolPairScreen}{$-$12.7}
\newcommand{\ocPoolPairScreenCI}{[$-$22.4, $-$3.1]}
\newcommand{\ocPoolSpeechEither}{15}
\newcommand{\ocCmN}{75}
\newcommand{\ocMixedN}{155}
\newcommand{\ocMixedLinked}{148}
\newcommand{\ocMixedOther}{7}
\newcommand{\ocLinkReview}{76}
\newcommand{\ocLinkLikely}{36}
\newcommand{\ocLinkSolver}{56}
\newcommand{\ocMixedVideoAV}{11.0}
\newcommand{\ocMixedVideoV}{13.3}
\newcommand{\ocRetMixed}{44.8}
\newcommand{\ocRetMixedCI}{[32.1, 56.6]}
\newcommand{\ocRetEither}{68.1}
\newcommand{\ocRetEitherCI}{[64.7, 71.4]}
\newcommand{\ocMixedVideoPairs}{96}
\newcommand{\ocMixedVideoQ}{60}
\newcommand{\ocGapNoExa}{14.9}
\newcommand{\ocGapNoExaCI}{[13.0, 16.7]}
\newcommand{\ocVAudio}{13.8}
\newcommand{\ocBlindAudio}{17.6}
\newcommand{\ocVAudioAllFail}{8.6}
\newcommand{\ocAllFailN}{646}
\newcommand{\ocAFAudio}{1.6}
\newcommand{\ocAFAudioCI}{[0.7, 2.7]}
\newcommand{\ocAFVisText}{8.1}
\newcommand{\ocAFVisTextCI}{[6.1, 10.3]}
\newcommand{\ocAFVisPic}{13.6}
\newcommand{\ocAFVisPicCI}{[7.0, 20.5]}
\newcommand{\ocAFMixed}{5.4}
\newcommand{\ocAFMixedCI}{[3.8, 7.1]}
\newcommand{\ocAFEither}{2.0}
\newcommand{\ocAFEitherCI}{[1.0, 3.0]}

\newcommand{\vnPlacePlJE}{38.4}
\newcommand{\vnPlacePlJF}{38.3}
\newcommand{\vnPlacePlIntApp}{$-$0.1}
\newcommand{\vnPlacePlIntAppCI}{[$-$0.3, +0.1]}
\newcommand{\vnPlaceDrJE}{35.1}
\newcommand{\vnPlaceDrJF}{34.7}
\newcommand{\vnPlaceDrIntApp}{$-$0.4}
\newcommand{\vnPlaceDrIntAppCI}{[$-$0.5, $-$0.1]}
\newcommand{\vnPlaceModelMin}{$-$0.5}
\newcommand{\vnPlaceModelMax}{+0.3}
\newcommand{\vnVsFiveDr}{35.3}
\newcommand{\vnLenN}{259}
\newcommand{\vnLenLec}{91}
\newcommand{\vnLenPlWords}{2,523}
\newcommand{\vnLenPlJFOne}{39.1}
\newcommand{\vnLenPlJFThree}{43.6}
\newcommand{\vnLenPlDiff}{+4.5}
\newcommand{\vnLenPlDiffCI}{[+2.7, +6.4]}
\newcommand{\vnLenPlVsAsrCI}{[$-$13.9, $-$3.4]}
\newcommand{\vnLenDrWords}{1,681}
\newcommand{\vnLenDrJFOne}{35.2}
\newcommand{\vnLenDrJFThree}{38.1}
\newcommand{\vnLenDrDiff}{+2.9}
\newcommand{\vnLenDrDiffCI}{[+1.1, +4.7]}
\newcommand{\vnLenDrVsAsrCI}{[$-$19.9, $-$8.7]}
\newcommand{\vnLenAsrJUThree}{52.4}
\newcommand{\vnLenPlVsAsr}{$-$8.8}
\newcommand{\vnLenDrVsAsr}{$-$14.3}
\newcommand{\vnLenAsrShareOne}{30}
\newcommand{\vnLenAsrShareThree}{73}
\newcommand{\vnLenAsrWordsThree}{2,072}
\newcommand{\vnReachKeys}{Qwen3.6 Planned and EXAONE-4.5 Planned}
\newcommand{\vnRatioAJF}{$-$0.8}
\newcommand{\vnRatioAJFCI}{[$-$3.2, +1.3]}
\newcommand{\vnRatioBJF}{+3.9}
\newcommand{\vnRatioBJFCI}{[+1.4, +6.6]}
\newcommand{\vnRatioCJF}{+6.2}
\newcommand{\vnRatioCJFCI}{[+2.9, +9.5]}
\newcommand{\vnRatioDJF}{+4.8}
\newcommand{\vnRatioDJFCI}{[+2.5, +7.3]}

\newcommand{\vxWzFT}{+4.5}
\newcommand{\vxWzZJT}{42.3}
\newcommand{\vxWzZJF}{28.3}
\newcommand{\vxNzFT}{+2.6}
\newcommand{\vxNzFTCI}{[+2.0, +3.3]}
\newcommand{\vxNzFU}{+0.2}
\newcommand{\vxNzFUCI}{[$-$0.4, +0.8]}
\newcommand{\vxDiD}{$-$1.9}
\newcommand{\vxDiDCI}{[$-$2.3, $-$1.4]}
\newcommand{\vxNzChAudFT}{+0.9}
\newcommand{\vxNzChAudFTCI}{[+0.1, +1.7]}
\newcommand{\vxNzChVtFT}{+6.3}
\newcommand{\vxNzChVtFTCI}{[+4.4, +8.2]}
\newcommand{\vxNzChVpFT}{+12.6}
\newcommand{\vxNzChVpFTCI}{[+6.4, +19.3]}
\newcommand{\vxNzChMixFT}{+4.6}
\newcommand{\vxNzChMixFTCI}{[+2.9, +6.5]}
\newcommand{\vxNzChMixFU}{+1.7}
\newcommand{\vxNzChMixFUCI}{[+0.1, +3.3]}
\newcommand{\vxNzChEitFT}{+0.7}
\newcommand{\vxNzChEitFTCI}{[0.0, +1.4]}
\newcommand{\vxNzChEitFU}{$-$0.9}
\newcommand{\vxNzChEitFUCI}{[$-$1.8, $-$0.1]}
\newcommand{\vxIrRT}{+1.0}
\newcommand{\vxIrRTCI}{[+0.7, +1.3]}
\newcommand{\vxIrUR}{+3.5}
\newcommand{\vxIrURCI}{[+2.9, +4.1]}
\newcommand{\vxIrZJT}{42.3}
\newcommand{\vxIrZJR}{35.5}
\newcommand{\vxFullAsr}{64.4}
\newcommand{\vxFullVsVideo}{+15.5}
\newcommand{\vxFullVsVideoCI}{[+12.8, +18.2]}
\newcommand{\vxRetainPlJT}{52}
\newcommand{\vxRetainPlJF}{60}
\newcommand{\vxRetainAsrJT}{40}
\newcommand{\vxFullAsrAud}{92.2}
\newcommand{\vxFullAsrVp}{27.4}
\newcommand{\vxFullAsrMix}{4.6}
\newcommand{\vxFullAsrEit}{88.1}
\newcommand{\vxSegAll}{57.8}
\newcommand{\vxVidAll}{48.9}
\newcommand{\vxSegGain}{+8.9}
\newcommand{\vxSegGainCI}{[+7.4, +10.3]}
\newcommand{\vxAvAAud}{77.3}
\newcommand{\vxAvVAud}{18.8}
\newcommand{\vxAvAVt}{14.8}
\newcommand{\vxAvVVt}{82.0}
\newcommand{\vxSegMix}{16.5}
\newcommand{\vxVidMix}{12.4}
\newcommand{\vxChMixN}{155}
\newcommand{\vxNoneVidMix}{95}
\newcommand{\vxNoneSegMix}{77}
\newcommand{\vxAvAMix}{4.8}
\newcommand{\vxAvVMix}{13.2}
\newcommand{\vxAvBMix}{22.3}
\newcommand{\vxAvOnlyBothMix}{20}
\newcommand{\vxAvAEit}{78.8}
\newcommand{\vxAvVEit}{72.2}
\newcommand{\vxSegFlatModels}{Qwen3.6 and Gemma-4}
\newcommand{\vxSegZQs}{15.5}
\newcommand{\vxSegZGe}{34.4}

\newcommand{\vyFrVqDAll}{+1.3}
\newcommand{\vyFrVqDAllCI}{[$-$0.8, +3.3]}
\newcommand{\vyVqAll}{55.3}
\newcommand{\vyVqLen}{50.6}
\newcommand{\vyFrTwelve}{40.5}
\newcommand{\vyFrSixtyFour}{56.6}
\newcommand{\vyPlZero}{33.9}
\newcommand{\vyLAsrThreeTwelve}{60.6}
\newcommand{\vyLPlThreeTwelve}{51.0}
\newcommand{\vyDAllPvAUZero}{+6.0}
\newcommand{\vyDLenPvAThreeUZero}{$-$4.7}
\newcommand{\vyDLenPvAThreeUZeroCI}{[$-$10.8, +1.3]}
\newcommand{\vyDLenPThreevPOneUZero}{+6.9}
\newcommand{\vyDLenAThreevAOneUZero}{+15.1}
\newcommand{\vyDAllPvNoneUThree}{+23.8}
\newcommand{\vyDAllPvDUTwelve}{+2.5}
\newcommand{\vyDAllPvDUTwelveCI}{[+1.4, +3.6]}
\newcommand{\vyDAllPvAUTwelve}{+0.4}
\newcommand{\vyDAllPvAUTwelveCI}{[$-$2.1, +3.0]}
\newcommand{\vyDAllPvNoneUTwelve}{+9.2}
\newcommand{\vyDAllPgainUTwelve}{+15.7}
\newcommand{\vyDAllAgainUTwelve}{+21.3}
\newcommand{\vyDLenPvDThreeUTwelve}{+4.9}
\newcommand{\vyDLenPvDThreeUTwelveCI}{[+2.4, +7.5]}
\newcommand{\vyDLenPvAThreeUTwelve}{$-$9.7}
\newcommand{\vyDLenPvAThreeUTwelveCI}{[$-$16.0, $-$3.5]}
\newcommand{\vyDLenPThreevPOneUTwelve}{+2.5}
\newcommand{\vyDLenAThreevAOneUTwelve}{+11.6}
\newcommand{\vyDAllPvDUSixtyFour}{+2.5}
\newcommand{\vyDAllPvDUSixtyFourCI}{[+1.5, +3.5]}
\newcommand{\vyDAllPvAUSixtyFour}{$-$1.3}
\newcommand{\vyDAllPvAUSixtyFourCI}{[$-$3.5, +0.8]}
\newcommand{\vyDAllPvNoneUSixtyFour}{+4.5}
\newcommand{\vyOcrFull}{77.0}
\newcommand{\vyOcrAsrFull}{67.1}
\newcommand{\vyOcrFullGain}{+9.9}
\newcommand{\vyOcrFullGainCI}{[+7.8, +12.1]}
\newcommand{\vyOcrExcGain}{$-$0.8}
\newcommand{\vyOcrExcGainCI}{[$-$4.1, +2.4]}
\newcommand{\vyOcrExcVsPlText}{$-$6.7}
\newcommand{\vyOcrExcVsPlTextCI}{[$-$9.6, $-$3.8]}
\newcommand{\vyOcrExcVsPlFig}{$-$13.7}
\newcommand{\vyOcrExcVsPlFigCI}{[$-$16.6, $-$10.7]}
\newcommand{\vyOcrChAudGain}{$-$8.6}
\newcommand{\vyOcrChAudGainCI}{[$-$15.2, $-$1.9]}
\newcommand{\vyOcrChVtGain}{+12.4}
\newcommand{\vyOcrChVtGainCI}{[+6.0, +18.7]}
\newcommand{\vyOcrChVtFull}{71.0}
\newcommand{\vyOcrChVtAsrFull}{33.3}
\newcommand{\vyOcrScreenShare}{27.4}

\newcommand{\vlOmniLec}{395}
\newcommand{\vlOmniOverForty}{122}
\newcommand{\vlOmniDirRed}{84}
\newcommand{\vlOmniDirRedPct}{21.3}
\newcommand{\vlOmniDirKeepPct}{82}
\newcommand{\vlOmniPlanRed}{32}
\newcommand{\vlOmniPlanRedPct}{8.1}
\newcommand{\vlOmniVqRed}{64}
\newcommand{\vlOmniVqRedPct}{16.2}

\newcommand{\flOmOneTwelveKB}{335.3~kB}
\newcommand{\flOmThreeTwelve}{64.1}
\newcommand{\flOmThreeTextKB}{18.4~kB}
\newcommand{\flOmThreeWords}{2,568}
\newcommand{\flOmFourWords}{2,553}
\newcommand{\flOmFiveWords}{2,387}
\newcommand{\flQsThreeWords}{2,925}
\newcommand{\flQsFourWords}{3,549}
\newcommand{\flQsFiveWords}{3,508}

\newcommand{\ccOGAll}{$-$2.8}
\newcommand{\ccOGAllCI}{[$-$5.9, +0.3]}
\newcommand{\ccOGAud}{17.3}
\newcommand{\ccOGAudCI}{[+11.9, +22.7]}
\newcommand{\ccOGVis}{18.5}
\newcommand{\ccOGVisCI}{[+12.0, +25.2]}
\newcommand{\ccFailN}{646}
\newcommand{\ccBfOGAud}{+15.8}
\newcommand{\ccBfOGAudCI}{[+9.4, +22.4]}
\newcommand{\ccBfOGVis}{$-$16.2}
\newcommand{\ccBfOGVisCI}{[$-$24.1, $-$8.3]}
\newcommand{\ccBestVsEx}{+13.7}
\newcommand{\ccWorstVsEx}{$-$12.1}
\newcommand{\ccOmniPlAud}{+16.2}
\newcommand{\ccOmniPlAudCI}{[+9.6, +22.7]}
\newcommand{\ccAvPlAud}{+8.6}
\newcommand{\ccAvPlAudCI}{[+2.5, +14.9]}
\newcommand{\ccAvDrAud}{$-$5.1}
\newcommand{\ccAvDrAudCI}{[$-$11.1, +0.8]}
\newcommand{\ccExFrGain}{8.1}
\newcommand{\ccPickDrQsix}{+1.4}
\newcommand{\ccPickDrQsixCI}{[+0.3, +2.4]}
\newcommand{\ccPickDrGemma}{+1.1}
\newcommand{\ccPickDrGemmaCI}{[+0.1, +2.2]}
\newcommand{\ccPickDrNemo}{$-$2.0}
\newcommand{\ccPickDrNemoCI}{[$-$3.2, $-$0.9]}
\newcommand{\ccPickDrExa}{$-$1.9}
\newcommand{\ccPickDrExaCI}{[$-$3.2, $-$0.7]}
\newcommand{\ccPickRestPl}{+0.1}
\newcommand{\ccPickRestPlCI}{[$-$0.5, +0.8]}
\newcommand{\ccPickRestDr}{+0.9}
\newcommand{\ccPickRestDrCI}{[0.0, +1.8]}
\newcommand{\ccSwitchBack}{953}
\newcommand{\ccSwitch}{968}
\newcommand{\ccSwitchN}{25,950}
\newcommand{\ccSevPlNemo}{37.2}
\newcommand{\ccSevPlExa}{15.8}
\newcommand{\ccSevPlRest}{10.5}
\newcommand{\ccSevDrNemo}{21.0}
\newcommand{\ccSevDrExa}{21.5}
\newcommand{\ccSevDrRest}{4.6}
\newcommand{\ccSevDrIn}{91}
\newcommand{\ccOwnPl}{38.3}
\newcommand{\ccVid}{48.9}
\newcommand{\ccGap}{10.6}
\newcommand{\ccGapCI}{[+9.0, +12.2]}
\newcommand{\ccGapMin}{13.5}
\newcommand{\ccGapMax}{16.1}
\newcommand{\ccImpKey}{47.2}
\newcommand{\ccImpDet}{24.1}
\newcommand{\ccOmniEn}{51.1}
\newcommand{\ccOmniKo}{43.0}
\newcommand{\ccNemoEn}{44.1}
\newcommand{\ccNemoKo}{22.0}
\newcommand{\ccGemmaEn}{42.4}
\newcommand{\ccGemmaKo}{42.2}
\newcommand{\ccOmniGemmaEn}{8.8}
\newcommand{\ccOmniGemmaEnCI}{[+4.5, +12.9]}
\newcommand{\ccOmniGemmaKo}{+0.8}
\newcommand{\ccOmniGemmaKoCI}{[$-$4.1, +5.6]}
\newcommand{\ccOmniGemmaLang}{7.9}
\newcommand{\ccOmniGemmaLangCI}{[+1.7, +14.3]}
\newcommand{\ccGDrAll}{$-$0.1}
\newcommand{\ccGDrAllCI}{[$-$2.4, +2.1]}
\newcommand{\ccGDrAud}{+18.9}
\newcommand{\ccGDrAudCI}{[+14.5, +23.3]}
\newcommand{\ccGDrAudAbs}{18.9}
\newcommand{\ccGDrVis}{$-$11.7}
\newcommand{\ccGDrVisCI}{[$-$15.9, $-$7.4]}
\newcommand{\ccGDrVisAbs}{11.7}
\newcommand{\ccGDrEnOmni}{41.1}
\newcommand{\ccGDrEnSees}{34.4}
\newcommand{\ccGDrEnAll}{+6.7}
\newcommand{\ccGDrEnAllCI}{[+3.9, +9.5]}
\newcommand{\ccGDrEnAllAbs}{6.7}
\newcommand{\ccGDrEnAud}{+23.8}
\newcommand{\ccGDrEnAudAbs}{23.8}
\newcommand{\ccGDrEnVis}{$-$9.6}
\newcommand{\ccGDrKoOmni}{25.4}
\newcommand{\ccGDrKoSees}{35.4}
\newcommand{\ccGDrKoAll}{$-$10.0}
\newcommand{\ccGDrKoAllCI}{[$-$12.6, $-$7.2]}
\newcommand{\ccGDrKoAllAbs}{10.0}
\newcommand{\ccGDrKoAud}{+5.9}
\newcommand{\ccGDrKoAudAbs}{5.9}
\newcommand{\ccGDrKoVis}{$-$14.6}
\newcommand{\ccGPlAll}{+5.3}
\newcommand{\ccGPlAllCI}{[+3.0, +7.6]}
\newcommand{\ccGPlAllAbs}{5.3}
\newcommand{\ccGPlAud}{+31.7}
\newcommand{\ccGPlAudCI}{[+27.2, +36.4]}
\newcommand{\ccGPlVis}{$-$8.8}
\newcommand{\ccGPlVisCI}{[$-$13.3, $-$4.2]}
\newcommand{\ccGPlEnOmni}{47.6}
\newcommand{\ccGPlEnSees}{36.7}
\newcommand{\ccGPlEnAll}{+10.9}
\newcommand{\ccGPlEnAud}{+37.8}
\newcommand{\ccGPlEnVis}{$-$7.5}
\newcommand{\ccGPlKoOmni}{32.5}
\newcommand{\ccGPlKoSees}{35.4}
\newcommand{\ccGPlKoAll}{$-$2.9}
\newcommand{\ccGPlKoAud}{+15.3}
\newcommand{\ccGPlKoVis}{$-$10.5}
\newcommand{\ccSpTen}{0.99}
\newcommand{\ccOwnDrGemma}{+2.7}
\newcommand{\ccOwnDrGemmaCI}{[+1.1, +4.5]}
\newcommand{\ccOwnDrRestMin}{$-$0.9}
\newcommand{\ccOwnDrRestMax}{+1.2}
\newcommand{\ccPDAudAv}{+13.6}
\newcommand{\ccPDAudAvCI}{[+9.4, +18.2]}
\newcommand{\ccPDAudV}{+0.9}
\newcommand{\ccPDAudVCI}{[$-$0.6, +2.3]}
\newcommand{\ccPDVisExa}{+11.0}
\newcommand{\ccPDVisExaCI}{[+5.7, +16.4]}
\newcommand{\ccLooN}{32}
\newcommand{\ccLooPDOmni}{1.9}
\newcommand{\ccLooPDOmniCI}{[+0.7, +3.1]}
\newcommand{\ccLooExOmni}{1.9}
\newcommand{\ccLooExOmniCI}{[$-$0.7, +4.6]}
\newcommand{\ccLooPDMin}{1.9}
\newcommand{\ccLooPDMax}{4.5}
\newcommand{\ccLooFrMin}{3.8}
\newcommand{\ccLooFrMax}{4.9}
\newcommand{\ccLooPickMin}{$-$0.1}
\newcommand{\ccLooPickMax}{0.2}
\newcommand{\ccLooExMin}{1.9}
\newcommand{\ccLooExMax}{6.5}
\newcommand{\ccCopyN}{589}
\newcommand{\ccCopyNemo}{446}
\newcommand{\ccCopyOmni}{130}
\newcommand{\ccCopyV}{13}
\newcommand{\ccReN}{82}
\newcommand{\ccShortAll}{$-$6.3}
\newcommand{\ccShortAllCI}{[$-$12.8, $-$0.2]}
\newcommand{\ccDurGap}{+11.9}
\newcommand{\ccDurGapCI}{[+5.3, +18.8]}
\newcommand{\ccCpDurGap}{+11.4}
\newcommand{\ccCpDurGapCI}{[+5.0, +18.2]}
\newcommand{\ccOGAudDet}{+15.4}
\newcommand{\ccOGAudDetCI}{[+6.2, +25.1]}
\newcommand{\ccOGVisDet}{$-$10.9}
\newcommand{\ccOGVisDetCI}{[$-$18.5, $-$3.5]}

\newcommand{\hdVtAv}{33.9}
\newcommand{\hdVtEx}{10.2}
\newcommand{\hdVpText}{16.4}
\newcommand{\hdVpSel}{31.1}
\newcommand{\hdPickPl}{0.1}
\newcommand{\hdPickDr}{$-$0.2}
\newcommand{\hdMixPick}{2.1}
\newcommand{\hdMixPickCI}{[0.7, 3.5]}
\newcommand{\hdEiDrop}{1.3}
\newcommand{\hdEiDropCI}{[0.4, 2.2]}
\newcommand{\hdMixPl}{10.3}
\newcommand{\hdShortEx}{49.6}
\newcommand{\hdShortPl}{43.3}
\newcommand{\hdMid}{6.1}
\newcommand{\hdMidCI}{[+2.8, +9.5]}
\newcommand{\hdFailPos}{24}
\newcommand{\hdFailPosAll}{49}
\newcommand{\hdFailPick}{0.20}
\newcommand{\hdFailPickCI}{[$-$0.56, 0.96]}
\newcommand{\hdExaA}{30.1}
\newcommand{\hdExaZ}{28.5}
\newcommand{\hdExaOther}{9.6}
\newcommand{\hdAbsMin}{10.0}
\newcommand{\hdAbsMax}{49.6}
\newcommand{\hdSpAll}{0.91}
\newcommand{\hdSpSel}{0.96}
\newcommand{\hdOwnMin}{$-$1.2}
\newcommand{\hdOwnMax}{+1.1}
\newcommand{\hdBlPairs}{5,190}
\newcommand{\hdBlSolved}{810}
\newcommand{\hdDupNo}{4.20}
\newcommand{\hdBandIn}{3,559}
\newcommand{\hdBandPct}{90.1}
\newcommand{\hdOutPl}{138}
\newcommand{\hdOutDr}{253}
\newcommand{\hdFigNone}{153}
\newcommand{\hdFigSix}{1,672}
\newcommand{\hdFigPl}{3.90}
\newcommand{\hdFigDr}{4.11}
\newcommand{\hdRatio}{1,312}
\newcommand{\hdRatioLo}{564}
\newcommand{\hdRatioHi}{3,585}
\newcommand{\hdSixtyFour}{11.8}
\newcommand{\hdLoopDr}{96}
\newcommand{\hdLoopDrKo}{94}
\newcommand{\hdCondPl}{66.7}
\newcommand{\hdCondDr}{39.2}

\newcommand{\lsAvVidAud}{72.4}
\newcommand{\lsAvOwnPlAud}{48.6}
\newcommand{\lsAvOwnDrAud}{34.1}
\newcommand{\lsAvDrAud}{31.9}
\newcommand{\lsAvVidVis}{60.1}
\newcommand{\lsAvOwnDrVis}{36.6}
\newcommand{\lsLossDrAud}{38.2}
\newcommand{\lsLossDrVis}{23.5}
\newcommand{\lsLossDiffDr}{14.8}
\newcommand{\lsLossDiffDrCI}{[+7.2, +22.3]}
\newcommand{\lsLossDiffPl}{5.4}
\newcommand{\lsLossDiffPlCI}{[$-$2.2, +12.9]}
\newcommand{\lsLongEx}{+5.6}
\newcommand{\lsLongExCI}{[+2.9, +8.2]}
\newcommand{\lsPairEn}{+3.7}
\newcommand{\lsPairEnCI}{[0.0, +7.4]}
\newcommand{\lsPairAudEn}{+19.0}
\newcommand{\lsPairAudEnCI}{[+12.5, +25.8]}
\newcommand{\lsPairVisEn}{$-$12.7}
\newcommand{\lsPairVisEnCI}{[$-$21.3, $-$4.0]}
\newcommand{\lsExEn}{+7.1}
\newcommand{\lsExEnCI}{[+4.1, +10.1]}
\newcommand{\lsPairKo}{$-$12.3}
\newcommand{\lsPairKoCI}{[$-$16.8, $-$7.6]}
\newcommand{\lsPairAudKo}{+12.8}
\newcommand{\lsPairAudKoCI}{[+3.8, +22.3]}
\newcommand{\lsPairVisKo}{$-$26.5}
\newcommand{\lsPairVisKoCI}{[$-$36.4, $-$17.0]}
\newcommand{\lsExKo}{0.0}
\newcommand{\lsExKoCI}{[$-$4.1, +4.1]}
\newcommand{\lsPdExa}{+5.2}
\newcommand{\lsPdShort}{+13.4}
\newcommand{\lsPdShortCI}{[+8.0, +19.0]}
\newcommand{\lsPdIn}{+11.3}
\newcommand{\lsPdInCI}{[+5.5, +17.2]}
\newcommand{\lsKeepDrDiff}{+6.3}
\newcommand{\lsKeepDrDiffCI}{[$-$2.6, +15.3]}
\newcommand{\lsKeepDrAudX}{41.7}
\newcommand{\lsKeepDrVisX}{48.0}
\newcommand{\lsKeepAudX}{59.3}
\newcommand{\lsKeepVisX}{56.2}
\newcommand{\lsExAud}{37.7}
\newcommand{\lsExaOwn}{22.9}
\newcommand{\lsExaVid}{16.4}
\newcommand{\lsCpLossDr}{+18.9}
\newcommand{\lsCpLossDrCI}{[+9.9, +28.2]}
\newcommand{\lsCpLossPl}{+9.1}
\newcommand{\lsCpLossPlCI}{[+0.1, +18.2]}
\newcommand{\lsDropVidEn}{80.6}
\newcommand{\lsDropDrEn}{39.0}
\newcommand{\lsDropVidKo}{50.0}
\newcommand{\lsDropDrKo}{21.0}
\newcommand{\lsDropVidNb}{73.6}
\newcommand{\lsDropDrNb}{26.4}
\newcommand{\lsDropVidHu}{66.3}
\newcommand{\lsDropDrHu}{32.6}
\newcommand{\lsNemoVidKo}{18.8}
\newcommand{\lsDrExEn}{+2.6}
\newcommand{\lsDrExEnCI}{[$-$3.7, +9.1]}
\newcommand{\lsDrExKo}{$-$28.7}
\newcommand{\lsDrExKoCI}{[$-$39.7, $-$17.5]}

\newcommand{\lbOutKey}{503}
\newcommand{\lbWinKey}{126}
\newcommand{\lbLinkKey}{nine}
\newcommand{\lbRouteDiff}{178}
\newcommand{\lbNone}{nine}
\newcommand{\lbLinkOther}{20}
\newcommand{\lbLinkSingle}{15}
\newcommand{\lbLinkNone}{five}
\newcommand{\lbProvNeed}{57}
\newcommand{\lbProvImp}{58}
\newcommand{\lbProvANeed}{53}
\newcommand{\lbProvAImp}{57}
\newcommand{\lbProvStdNoShort}{8.8}
\newcommand{\lbProvStdNoShortCI}{[2.6, 15.0]}
\newcommand{\lbProvLossStd}{$-$3.8}
\newcommand{\lbProvLossStdCI}{[$-$8.1, 0.5]}

\newcommand{\bgOmThreeText}{83}
\newcommand{\bgOmOneTwelve}{85}
\newcommand{\bgOmThreeTwelve}{95}
\newcommand{\bgQsThreeText}{85}
\newcommand{\bgQsOneTwelve}{90}
\newcommand{\bgShareBoth}{0.3}
\newcommand{\vqAllOm}{66.7}
\newcommand{\vqAllNe}{50.2}
\newcommand{\vqAllQs}{55.3}
\newcommand{\vqAllGe}{55.8}
\newcommand{\vqAllEx}{16.4}

\title{Do Video-LLMs Write Good Lecture Summaries?\\Measuring What They Keep of Speech and Screen}

\newcommand{\blk}[1]{{\hypersetup{linkcolor=black}#1}}

\author{
\textbf{Hyeonwoo Jung}\blk{\thanks{Equal contribution.}\footnotemark[3]} \quad
\textbf{Hyunwook Yoon}\blk{\footnotemark[1]} \quad
\textbf{Sanghee Park} \quad
\textbf{Jinbae Im} \quad
\textbf{Geewook Kim}\blk{\thanks{Corresponding author.}} \\
NAVER CLOUD AI \\
\texttt{\{hyeonwoo.jung, hyunwook.yoon, sang.hee.park, jinbae.im, gw.kim\}@navercorp.com}
}

\begin{document}
\maketitle

\begingroup
\renewcommand\thefootnote{\fnsymbol{footnote}}
\footnotetext[3]{Work done during an internship at NAVER CLOUD AI.}
\endgroup

\begin{abstract}
Video large language models (Video-LLMs) are often used to summarize long lectures, so that people can get the content without watching them and systems can index it for search and retrieval.
Such a summary can pass on only what it keeps, yet current benchmarks do not show what a summary leaves out.
We present \textsc{AVLecSumm}, in which \vfItems{} questions on \vfLectures{} English and Korean lectures must be answered from a model's summary alone and are labeled by whether the answer was said, shown, or both.
The summaries are notes with screenshots, text with a few video frames, written by two omni models that also take the audio and by three vision-only models.
A summary has to leave things out, but we find that Video-LLMs make poor use of its limited length.
With the video available, omni models answer \lsAvVidAud\% of the questions about what was only said, but only \lsAvOwnDrAud\% from summaries written in a single pass, which is no better than cutting the transcript evenly to the same length.
The same models keep considerably more in a summary of the same length when they first divide the lecture into parts and take notes on each part.
What is shown is best kept by showing it again, and a few added frames improve every summary, especially on questions about charts and diagrams.
\end{abstract}
\section{Introduction}
\label{sec:introduction}

\begin{figure*}[t]
  \centering
  \includegraphics[width=\textwidth]{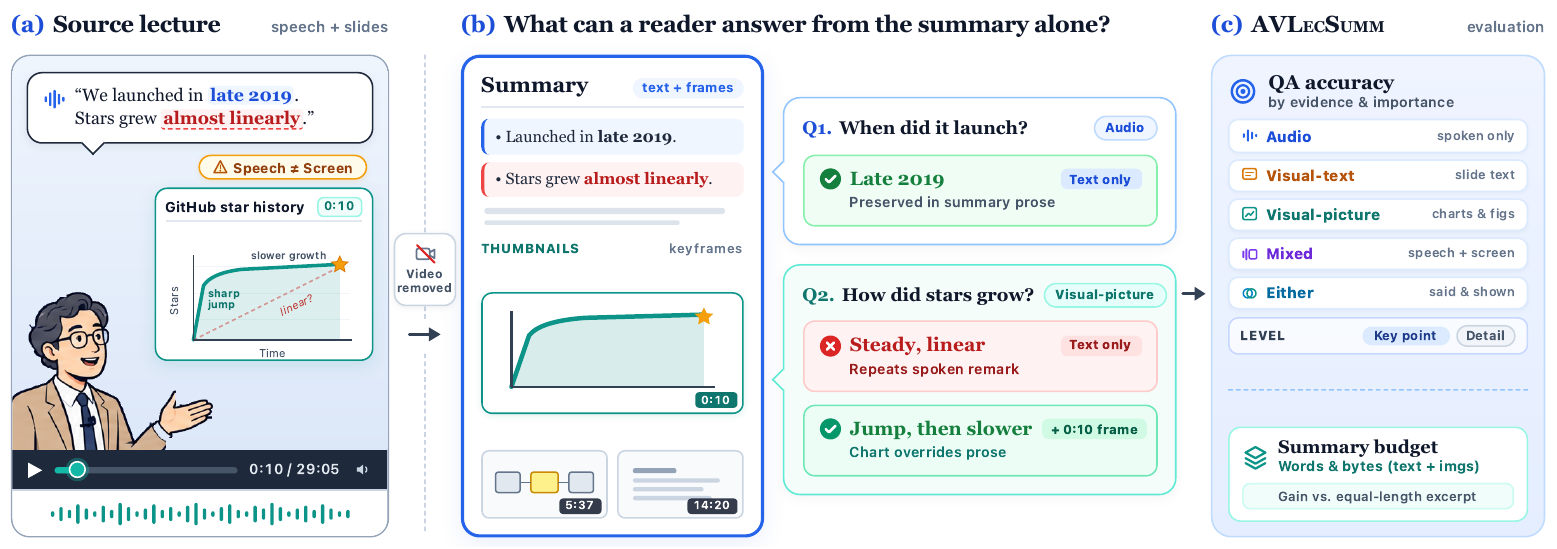}
  \caption{Adapted from the openwifi lecture (a), where speech (``almost linearly'') diverges from the on-screen star chart. Once the video is removed (b), summary text preserves the spoken launch date (Q1) but misleads the reader on Q2 (\emph{Text only}); pairing the same text with the \texttt{0:10} chart frame lets the reader recognize the early surge. \textsc{AVLecSumm} (c) evaluates summary-only QA across five evidence channels, two importance levels, and summary budget in words and delivered bytes. Video and slides by Xianjun Jiao, \href{https://archive.fosdem.org/2022/schedule/event/radio_openwifi/}{FOSDEM~2022} (\href{https://creativecommons.org/licenses/by/2.0/be/}{CC BY}).}
  \label{fig:reader}
\end{figure*}

A common use of video large language models (Video-LLMs) is to summarize a long video.
People read the summary to get the content of a lecture without watching it, and systems index it for search and retrieval in place of the video \citep{chen2026videoemem,liang2026reel}.
The summary need not be text alone, since like notes with screenshots it can hold a page of text together with a few frames from the video.
Answering questions directly from the video does not replace a summary, because its reader does not know in advance what to ask, and a summary written once has to serve every later need.
A summary can therefore only be as useful as what it keeps.
A lecture carries information both in what is said and in what is shown, so we call a summary good if it keeps both within a limited length, and we ask whether Video-LLMs write good summaries in this sense.

Current evaluations do not answer this question.
Most video benchmarks ask their questions while the model has the video \citep{fu2024videomme,wang2024lvbench,chandrasegaran2024hourvideo,hu2025videommmu}, which measures what a model understands when asked but not what it keeps when it writes a summary before any question is known.
Question answering (QA) from the summary alone does measure what a summary keeps \citep{eyal2019apes,deutsch2021qaeval,scialom2021questeval,jung2025qeva}, but it is usually reported as a single accuracy score that does not say what was lost.
Figure~\ref{fig:reader} shows why this matters.
The lecturer calls the growth of openwifi's GitHub stars almost linear, while the chart on the screen shows a sharp early rise.
A reader model given the text summary, or even the full transcript, concludes that the growth was steady, and it recognizes the early rise once the frame with the chart is placed beside the text.

We introduce \textsc{AVLecSumm} to measure what a summary keeps of the speech and of the screen.
It contains \vfItems{} questions on \vfLectures{} English and Korean lectures.
Each question is answered from the summary alone and is labeled by the evidence it needs (speech, screen, both, or either) and by whether it concerns a key point or a detail, so that a wrong answer shows which part of the lecture the summary lost.
We use it to evaluate summaries written by five open-weight models, two omni models that take the audio and the frames as input and three vision-only models that take only the frames.

Our main finding is that Video-LLMs make poor use of the limited length of a summary.
With the video in view, omni models answer \lsAvVidAud\% of the questions about what was only said, but from the summaries they write in one pass (\emph{Direct}) they answer only \lsAvOwnDrAud\%.
A summary has to leave things out, so some loss is no surprise, and writing everything down is not an option within the length.
But three results show that the space is not used well.
First, the loss is not limited to details, since readers of these summaries answer only 35.0\% of the speech questions that concern key points.
Second, passages cut evenly from the transcript to the same length keep at least as much of the speech (\lsExAud\% for their readers, against \lsAvDrAud\% for readers of the summaries), so the model's choice of what to keep does no better than a blind cut.
Third, the same model keeps more at the same length when it works in steps (\emph{Planned}), dividing the lecture into several parts, taking notes on each part, and writing the summary from its notes, which raises the \lsAvOwnDrAud\% to \lsAvOwnPlAud\% at the cost of more model calls.
The screen is lost for a different reason, namely that part of what it shows cannot be put into words.
A few frames beside the text help every summary, and they help most on questions about pictures, where accuracy rises from 16.4\% to 31.1\%.
Even so, the best summaries we test answer only \vfBestJF\% of all questions.

In summary, this paper makes three contributions.
\begin{itemize}
  \item We introduce \textsc{AVLecSumm}, a benchmark of \vfItems{} questions on \vfLectures{} English and Korean lectures that measures, from the summary alone, how much of the speech and how much of the screen a lecture summary keeps (Sections~\ref{sec:benchmark} and~\ref{sec:protocol}).
  \item We show that Video-LLMs make poor use of the limited length of a summary. The one-pass summaries of omni models keep no more of the speech than a blind cut of the transcript, although the same models answer most questions about the speech with the video in view and keep more at the same length when they take notes first (Section~\ref{sec:results}).
  \item We identify what makes a summary better, namely audio input, note-taking before writing, and a few frames beside the text, and we show that the results differ between English and Korean lectures (Sections~\ref{sec:results} and~\ref{sec:analysis}).
\end{itemize}
\section{Related Work}
\label{sec:related_work}

\begin{table*}[t]
  \centering\footnotesize
  \renewcommand{\arraystretch}{1.1}
  \setlength{\tabcolsep}{2.5pt}
  \newcommand{\absent}{\textcolor{black!40}{--}}
  \definecolor{comparisonink}{HTML}{194A79}
  \begin{tabular}{@{}llrllcl@{}}
    \toprule
    \textbf{Benchmark} & \textbf{Domain} & \textbf{Min.} & \textbf{Summ.\ eval.} & \textbf{Modality tags} & \textbf{Key/Det.} & \textbf{Budget} \\
    \midrule
    \rowcolor{bandgray}[2pt][\tabcolsep]\multicolumn{7}{@{\hspace{2pt}}l}{\scriptsize\textit{Video summary evaluation}} \\
    QEVA \citep{jung2025qeva} & Narrative & 15 & Summ.\ QA$^{*}$ & \absent & \absent & \absent \\
    MFactSum \citep{pennec2025mfactsum} & TV & 30--60 & Ref.\ facts & Transcript, Visual & \absent & Similar length \\
    ViSIL \citep{li2026visil} & General & $<4$ & Info-loss/VQA & \absent & \absent & Token/latency \\
    LVSum \citep{patel2026lvsum} & General & 16 & Ref.\ + judge & \absent & \absent & Video share \\
    LEMON \citep{yu2026lemon} & Lectures & 3 & Ref.\ (gen.) & Filtered only & \absent & \absent \\
    EduStruct \citep{liu2026kcvr} & Lectures & 12 & Ref.\ + graph & \absent & \absent & \absent \\
    \rowcolor{bandgray}[2pt][\tabcolsep]\multicolumn{7}{@{\hspace{2pt}}l}{\scriptsize\textit{Modality-tagged video QA}} \\
    MCIF \citep{papi2025mcif} & Lectures & 6 & Ref.\ (sep.) & Audio, Visual, Either & \absent & \absent \\
    JointAVBench \citep{chao2025jointavbench} & Movies & 1.6 & \absent\ (QA only) & Mixed only & \absent & \absent \\
    \midrule
    \rowcolor{heat2}
    \textcolor{comparisonink}{\textbf{\textsc{AVLecSumm}}} & \textbf{Lectures} & \textbf{\vfMeanMinAll} & \textbf{Summ.\ QA} & \textbf{Audio, Visual$^{\ddagger}$, Either, Mixed} & \yes & \textbf{Words/bytes} \\
    \bottomrule
  \end{tabular}
  \caption{Comparison of video summarization and modality-tagged video QA benchmarks. \emph{Summ.\ eval.} contrasts reference-free summary QA (\emph{Summ.\ QA}) with reference-based metrics (\emph{Ref.}). \emph{Modality tags} list per-question evidence channels (\emph{Either}: speech or visuals alone suffice; \emph{Mixed}: both required; $^{\ddagger}$split into on-screen text and pictures). \emph{Key/Det.} separates main points from details. \emph{Budget} notes whether summary length or multimodal cost is controlled (ours: words and delivered bytes across text and images). $^{*}$Coverage and chronology via summary QA; factuality checks against the video.}
  \label{tab:compare}
\end{table*}

\paragraph{Summary evaluation.}
QA-based evaluation scores summaries by answering questions from the summary alone, built from reference highlights \citep{eyal2019apes}, reference summaries \citep{deutsch2021qaeval}, or the source \citep{scialom2021questeval}.
Even metrics that check factual precision \citep{wang2020qags} or pair it with recall \citep{scialom2021questeval} allow copying longer spans or the full source to score highest without a length budget.
QEVA extends reference-free QA to narrative videos \citep{jung2025qeva}, and students have taken quizzes from lecture summaries \citep{gonzalez2023lecturesummaries}, whereas lecture benchmarks still score against references \citep{papi2025mcif,liu2026kcvr,yu2026lemon}.
For TV episodes, MFactSum separately scores the recall of visual and transcript facts taken from a reference summary \citep{pennec2025mfactsum}.
For lectures, \textsc{AVLecSumm} evaluates summaries that combine text and frames, and scores each modality on both key points and details.
Because accuracy rises with length and judges exhibit length bias and self-preference \citep{zarei2026lengthbias,panickssery2024selfpref}, we compare summaries at matched lengths against source excerpts and cross-evaluate with multiple readers.

\paragraph{Long video and multimodal summarization.}
Long-video benchmarks \citep{fu2024videomme,chandrasegaran2024hourvideo,wang2024lvbench,hu2025videommmu,kurpath2025longshot} test QA with the video in view rather than from a standalone summary, while reusable video memory \citep{chen2026videoemem} motivates compact write-once representations.
Summarization benchmarks either score against references \citep{patel2026lvsum,liu2026kcvr,yu2026lemon} or cover short clips under four minutes \citep{li2026visil}, whereas text-only work explores length-controlled summarization \citep{sarkhel2020controllable} and QA under fixed token budgets \citep{liu2026gaccbench}; multimodal summaries also pair text with images \citep{zhu2018msmo,li2020vmsmo}.
\textsc{AVLecSumm} brings budget-aware multimodal QA to full-length lectures, comparing direct and part-based summarization and trading prose against frames under word and byte budgets.

\paragraph{Multimodal QA.}
Multimodal questions are often solvable from one frame, without audio \citep{kim2025videollmslisten}, or without visual input at all \citep{chen2024mmstar}.
MCIF's audio-video tag means either channel suffices \citep{papi2025mcif}, while JointAVBench keeps only joint questions on 97-second movie clips \citep{chao2025jointavbench}.
The two cases differ: a date spoken aloud and printed on a slide survives losing either channel, whereas identifying which curve the speaker calls surprising requires both.
\textsc{AVLecSumm} separates both categories, splits on-screen text from pictures, and labels key points versus details (Table~\ref{tab:compare}).

\section{Benchmark}
\label{sec:benchmark}
Each item consists of a lecture, a multiple-choice question with eight options, its answer, its \emph{source segment} (the part of the lecture the question was written from), and labels for importance and required evidence.
In the main evaluation, the reader receives only the summary, question, and options.

\subsection{Dataset Construction}
\label{sec:construction}

\paragraph{Lectures.}
We collect publicly available Korean and English lecture recordings, such as open educational lectures and technical conference talks. Most are released under a Creative Commons Attribution (CC BY) or Attribution-ShareAlike (CC BY-SA) license, and the others are talks from NAVER's public developer channel.
We sample across length ranges, cap the number per source, and keep videos that are mostly speech over slides, a board, or a screen.
Each lecture is transcribed with automatic speech recognition (Whisper large-v3-turbo), and on-screen text is extracted; both help us write and check questions. Neither is supplied to the video summarizers.

\paragraph{Information types.}
A lecture carries information in what is said and in what is shown (Figure~\ref{fig:reader}).
A question needs \emph{Audio} information if its answer is said but not shown; \emph{Visual-text} if it is written on screen but not said, such as a number in a table or a line of code, which a text summary can copy; \emph{Visual-picture} if it is shown but not as text, such as the trend of a curve or the structure of a diagram, which text can only describe and a thumbnail can show; \emph{Mixed} if it needs both, as when the speaker singles out one of several items on screen; and \emph{Either} if it is both said and shown.

\paragraph{Question generation.}
No model that we evaluate takes part in building the questions (Appendix~\ref{app:construction}).
Qwen4-35B-A3B \citep{qwen2026qwen4} outlines each lecture and writes an \emph{outline question} for each main point of the outline.
To cover the whole lecture rather than its most salient parts, it also writes \emph{window questions} in 90-second windows spread over the lecture, each aimed at one information type.
Qwen4 rarely writes a question that needs both the speech and the screen, so Claude Opus~5.5 \citep{anthropic2026opus55} writes the Mixed questions, in segments where the speaker refers to an item on the screen.
Every question has eight options of the same kind, length, and style, which puts chance at 12.5\%.

\paragraph{Shortcut removal.}
Qwen4 tries to answer each question without the lecture, from the question with its options and from the options alone, in two option orders.
A question answered correctly in at least half of the trials is a \emph{shortcut} \citep{chen2024mmstar,balepur2024artifacts}; the model that wrote it rewrites it once, and the rewrite is checked again.

\paragraph{Selection and review.}
We remove outline and window questions that Qwen4 cannot answer from their source segment and, from the rest, select questions that cover the main points and all evidence types (Appendix Table~\ref{tab:nextpipe}).
Kimi~K3.1~Pro \citep{moonshot2026kimik31} then reviews each selected question against its source segment, and we keep only those whose answer it judges correct.

\paragraph{Labels.}
Qwen4 then labels each question, given its answer.
For the evidence type, it judges from the transcript and frames of the source segment whether the speech alone, the screen alone, or only the two together identify the answer, and whether the evidence on the screen is text or a picture.
For importance, it reads the full transcript and judges whether a one-page illustrated summary of the lecture would include the answer: if so, the question is a \emph{key} question, and otherwise a \emph{detail} question.

\subsection{Dataset Statistics}
\label{sec:statistics}

\begin{figure}[t]
  \centering
  \includegraphics[width=\columnwidth]{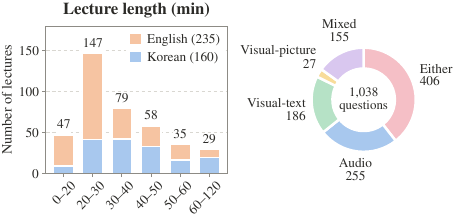}
  \caption{\textsc{AVLecSumm} at a glance. Left: lecture length by language. Right: questions by required evidence channel, without the nine that have none.}
  \label{fig:statsmain}
\end{figure}

\textsc{AVLecSumm} has \vfItems{} questions on \vfLectures{} lectures (\dsLecKo{} Korean, \dsLecEn{} English; \vfHours{} hours in total), and \dsMain{} of the questions are labeled key.
A lecture lasts \vfMeanMinAll{} minutes on average (Figure~\ref{fig:statsmain}, left), longer than the videos of most previous summary benchmarks (Table~\ref{tab:compare}).
Either and Audio questions are the most common (Figure~\ref{fig:statsmain}, right), and Visual-picture questions are the rarest, because most of what a lecture shows is text.

\section{Evaluation Protocol}
\label{sec:protocol}
\begin{table*}[t]
\centering\small
\setlength{\tabcolsep}{4.2pt}
\begin{tabular}{@{}lll rrrr rrrr @{\hspace{10pt}}r r@{}}
\toprule
 & & & \multicolumn{4}{c}{Key points (638)} & \multicolumn{4}{c}{Details (400)} & \multicolumn{2}{c}{Overall (1,038)}\\
\cmidrule(lr){4-7}\cmidrule(lr){8-11}\cmidrule(l){12-13}
Model & Input & Mode & Audio & Visual & Mixed & Either & Audio & Visual & Mixed & Either & All & Excl.\ self\\
\textcolor{black!55}{Questions} &  &  & \textcolor{black!55}{181} & \textcolor{black!55}{75} & \textcolor{black!55}{11} & \textcolor{black!55}{369} & \textcolor{black!55}{74} & \textcolor{black!55}{138} & \textcolor{black!55}{144} & \textcolor{black!55}{37} & \textcolor{black!55}{1,038} & \\
\midrule
Qwen3-Omni & AV & Direct & 37.1 & 45.9 & 25.5 & 54.0 & 24.1 & 29.9 & 10.3 & 38.4 & 37.9 & 37.3\\
 &  & Planned & \textbf{56.1} & 62.1 & \textbf{30.9} & 59.1 & \textbf{46.8} & 37.7 & \underline{11.4} & \textbf{56.8} & \textbf{47.8} & \textbf{47.0}\\
\addlinespace[1.5pt]
Nemotron-3 & AV & Direct & 32.8 & 46.4 & 23.6 & 41.4 & 24.6 & 24.8 & 7.9 & 28.6 & 31.4 & 31.3\\
 &  & Planned & \underline{38.6} & 46.1 & 20.0 & 44.9 & \underline{35.4} & 29.4 & 5.7 & 37.8 & 35.1 & 35.3\\
\addlinespace[1.5pt]
\textit{Mean} & AV & Direct & 35.0 & 46.1 & 24.5 & 47.7 & 24.3 & 27.3 & 9.1 & 33.5 & 34.7 & 34.3\\
 &  & Planned & 47.3 & 54.1 & 25.5 & 52.0 & 41.1 & 33.6 & 8.5 & 47.3 & 41.5 & 41.1\\
\midrule
Qwen3.6 & V & Direct & 19.0 & \underline{78.4} & 23.6 & 63.8 & 8.6 & 40.7 & 10.3 & 34.6 & 40.8 & 40.2\\
 &  & Planned & 17.9 & \textbf{78.7} & \underline{29.1} & 58.8 & 10.5 & 39.9 & 10.0 & \underline{40.0} & 39.1 & 38.7\\
\addlinespace[1.5pt]
Gemma-4 & V & Direct & 17.8 & 75.5 & 23.6 & \textbf{66.3} & 5.7 & \underline{44.6} & 10.8 & 37.3 & 41.6 & 41.5\\
 &  & Planned & 17.0 & 77.6 & 23.6 & \underline{65.7} & 11.1 & \textbf{45.5} & \textbf{12.5} & 38.9 & \underline{42.3} & \underline{42.3}\\
\addlinespace[1.5pt]
EXAONE-4.5 & V & Direct & 9.7 & 32.8 & 20.0 & 35.6 & 5.7 & 24.5 & 4.7 & 17.8 & 22.0 & 22.8\\
 &  & Planned & 12.3 & 40.8 & 23.6 & 41.1 & 5.7 & 37.1 & 6.1 & 24.9 & 27.2 & 28.3\\
\addlinespace[1.5pt]
\textit{Mean} & V & Direct & 15.5 & 62.2 & 22.4 & 55.3 & 6.7 & 36.6 & 8.6 & 29.9 & 34.8 & 34.8\\
 &  & Planned & 15.7 & 65.7 & 25.5 & 55.2 & 9.1 & 40.8 & 9.5 & 34.6 & 36.2 & 36.4\\
\bottomrule
\end{tabular}
\caption{Accuracy (\%) on \vfItems{} questions with the frames selected by the summarizer. Direct summaries are written in one pass, Planned ones from notes on each part of the lecture. AV models receive audio and frames, V models only frames; Mean rows average the models of each group and are not ranked. Visual combines text and pictures; nine questions without an evidence type count only toward All. All averages the five readers; Excl.\ self leaves out the summarizer reading its own summary. Bold and underline mark the two highest scores per column. The multimodal summaries have a median size of 117 to 134\,kB per lecture and 3.9 to 4.3 frames on average, except Nemotron-3 Planned (79\,kB, 3.0 frames).}
\label{tab:main}
\end{table*}

We test a summary the way it is used: the video is gone, and the summary has to answer questions that its writer did not know.
A \emph{summarizer} turns each lecture into a document without seeing any question.
A \emph{reader} then answers each question from that document and nothing else.
What the reader can answer shows what the summary has kept, and what the summarizer itself can answer from the video shows what it had understood.

\subsection{Writing the summaries}
\label{sec:writing}
\paragraph{Models.}
We use five open-weight Video-LLMs of about 30 billion parameters, each as both summarizer and reader.
Two are omni models (AV in our tables), which hear the lecture as well as see it: Qwen3-Omni-30B-A3B \citep{xu2025qwen3omni} and Nemotron-3-Nano-Omni \citep{nvidia2026nemotronomni}.
Three are vision-only models (V), which see it without sound: Qwen3.6-35B-A3B \citep{qwen2026qwen36}, Gemma-4-31B \citep{gemma2026gemma4}, and EXAONE-4.5-33B \citep{choi2026exaone45}.
No model receives a transcript, so that we can see whether a model picks up the speech from the lecture itself.

\paragraph{Two ways of writing.}
We compare two ways of writing to see whether a model keeps more when it works through a lecture in parts.
With \emph{Direct}, it writes in one pass: it takes in the lecture at once, as 64 evenly spaced frames and, if it is an omni model, the audio, and writes the summary.
With \emph{Planned}, it first skims the whole lecture, divides it into three to eight parts where the topic changes, and decides what to look for in each.
It then takes notes on each part, from 16 frames and, if it is an omni model, the audio of that part, and writes the summary from its notes.
A single pass has to cover everything at once, whereas Planned lets the model use its view of the whole to divide the lecture and then attend to one part at a time.
We therefore expect Planned summaries to keep more, and test this in Section~\ref{sec:planning}.

\paragraph{Length and frames.}
A good summary keeps both the speech and the screen within a limited length.
We therefore compare summaries at one length, so that they differ in what they keep and not in how much space they have, and relax the limit in Section~\ref{sec:budget}.
For the main comparison, all summaries aim at 1,000 English words or 700 Korean \emph{eojeol} (space-delimited units).
A draft that is more than 10\% off is revised by the model that wrote it, and no final summary is more than 10\% too long (Appendix~\ref{app:prompts}).
The summarizer can place up to six frames in the text, each beside the sentence that refers to it.

Five models and two ways of writing give ten summaries of each lecture, and every model reads all ten.
When we compare the ten summaries below, each stands for one model and one way of writing, averaged over all lectures.

\subsection{What the readers receive}
\label{sec:reading}
\paragraph{The video and the summary.}
Each model answers the questions from the video itself, as 64 frames with the audio for AV models (\emph{Video QA}), and from its own summary.
Video QA shows what the model understands of a lecture when it is asked, and the drop from there to its own summary shows what it did not write down.

\paragraph{Reference points.}
A summary has to leave things out, so we also measure how much its length alone would cost.
Readers answer from an \emph{excerpt} of the speech transcript: passages taken at even intervals, without any choice of what matters, cut to the length of a summary and paired with evenly spaced frames (Appendix~\ref{app:effects}).
They also answer from the full transcript, and from the question and its options alone, which shows how much can be guessed.

\paragraph{Same text, different frames.}
To see what the frames contribute, readers get each summary in three versions with the same prose.
\emph{Text} has no frames, \emph{Selected} has the frames that the summarizer chose, and \emph{Uniform} has the same number of evenly spaced frames of the lecture, put at the same points in the text.
Selected against Text shows what the frames add, and Selected against Uniform shows whether it matters which frames they are.

\subsection{Scoring}
\label{sec:scoring}
A reader chooses one of eight options or says that the answer is not in the summary.
We ask every question twice, the second time with the options in reverse order, and count it as solved only if both answers are correct.
Accuracy is the share of questions solved.
Unless we say otherwise, summaries come with their selected frames and scores are averaged over the five readers.
Differences are in percentage points; Appendix Table~\ref{tab:key} lists the main ones with their 95\% intervals.

\section{Main Results}
\label{sec:results}
\begin{figure*}[t]
\centering\includegraphics[width=\textwidth]{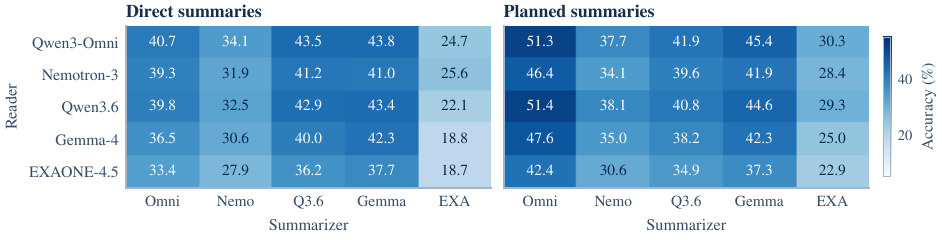}
\caption{Accuracy (\%) for each reader (row) and summarizer (column) on Direct and Planned summaries with their selected frames, over all 1,038 questions. The columns follow the order of the rows. All five readers rank the summaries almost identically.}
\label{fig:grid}
\end{figure*}
\begin{table}[t]
\centering\small
\setlength{\tabcolsep}{3.4pt}
\begin{tabular*}{\columnwidth}{@{\extracolsep{\fill}}l r rr rr@{}}
\toprule
 & & \multicolumn{2}{c}{Audio} & \multicolumn{2}{c}{Visual}\\
\cmidrule(lr){3-4}\cmidrule(l){5-6}
Answering from & Total & AV & V & AV & V\\
\midrule
The video & \ccVid & 72.4 & 16.1 & 60.1 & 62.0\\
Own summary, Direct & \vnVsFiveDr & 34.1 & 10.8 & 36.6 & 46.0\\
Own summary, Planned & \ccOwnPl & 48.6 & 12.4 & 41.8 & 47.9\\
\midrule
Full transcript & \vxFullAsr & \multicolumn{2}{c}{\vxFullAsrAud} & \multicolumn{2}{c}{31.0}\\
Excerpt, summary length & 34.1 & \multicolumn{2}{c}{\lsExAud} & \multicolumn{2}{c}{27.8}\\
\bottomrule
\end{tabular*}
\caption{Accuracy (\%) by what a model answers from, averaged over the five models (Total) or over the omni (AV) and the vision-only models (V). The video is 64 frames, with audio for AV models. A Planned summary with its frames takes 118.8\,kB, 0.09\% of the video file (medians; Appendix Table~\ref{tab:compress}). The excerpt has evenly spaced frames; both transcript rows average all five models.}
\label{tab:input}
\end{table}

\paragraph{What makes a summary worth reading.}
\label{sec:source}
About a thousand words and a few frames can stand in for much of a lecture, because they can hold both what was said and what was shown.
Models answer about three quarters as many questions from summaries that they wrote from their own notes (Planned) as from the video, although such a summary is less than a thousandth the size of the video file (Table~\ref{tab:input}).
With more words and frames it comes closer still (Section~\ref{sec:budget}).
A full transcript answers more questions overall (\vxFullAsr\%), but it holds only one side: it answers nine in ten questions about what was only said and fewer than one in three about what was only shown, at more than three times the length of a summary (Appendix~\ref{app:length}).
The worth of a summary therefore rests on keeping both sides.
Yet even the best of the ten summaries, which Qwen3-Omni writes from its notes, answers only \vfBestJF\% of the questions (Table~\ref{tab:main}).
We first show that Video-LLMs make poor use of the limited length of a summary (Section~\ref{sec:gap}), and then ask what makes a summary keep more: audio input (Section~\ref{sec:totals}), note-taking (Section~\ref{sec:planning}), and frames (Section~\ref{sec:selection}).

\subsection{Video-LLMs make poor use of the limited length of a summary}
\label{sec:gap}
Every model answers the same questions from the video and from its own summary, and the drop between the two is what its summary did not keep (Table~\ref{tab:input}).
For omni models the drop is larger on speech than on the screen.
With the video in view, omni models solve \lsAvVidAud\% of the Audio questions, yet from the summaries that they write in one pass (Direct) they solve less than half as many (\lsAvOwnDrAud\%).
On Visual questions they fall from \lsAvVidVis\% to \lsAvOwnDrVis\%, and vision-only models lose part of the screen as well.
EXAONE-4.5 is the exception: it solves few questions even from the video, and more from its own Planned summary (Appendix~\ref{app:validity}).

A summary has to leave things out, but the loss of speech goes beyond what its length requires.
It is not limited to details: readers of these summaries solve only 35.0\% of the Audio questions about key points (Table~\ref{tab:main}).
Nor does the length explain it, because an excerpt of the transcript cut evenly to the same length keeps at least as much of the speech (\lsExAud\% for its readers, against \lsAvDrAud\% for readers of the summaries).
Without frames on either side the difference is \ccAvDrAud{} points \ccAvDrAudCI{} (Appendix~\ref{app:effects}).
The model's choice of what to keep thus does no better than a blind cut, in either language (Section~\ref{sec:robust}).
And the same models keep more at the same length when they take notes first (Section~\ref{sec:planning}).

\subsection{Omni models keep more of the speech, vision-only models more of the screen}
\label{sec:totals}
What a summary keeps depends first on what the model receives.
When models write in one pass (Direct), omni models lead vision-only models by \ccGDrAudAbs{} points on what was only said and trail them by \ccGDrVisAbs{} on what was only shown (Appendix Table~\ref{tab:avloss}), for key points and details alike (Table~\ref{tab:main}).
Overall the two groups tie, and omni models take the lead only when they also take notes (by \ccGPlAllAbs{} points with Planned).
A total score hides this: two summaries can score the same and still leave their readers with different halves of a lecture, and Gemma-4 with Planned comes second of the ten without having heard a single lecture.
Changing the reader does not reveal it either: the five readers rank the ten summaries almost identically (Figure~\ref{fig:grid}; mean Spearman correlation \ccSpTen), and a model gains little from reading its own summary (Appendix~\ref{app:inputs}).

\paragraph{What each model is good at.}
The models differ within the groups as well.
Qwen3-Omni makes the most of hearing: its Planned summaries keep more of the speech than any others, key points and details alike, and are the best overall, but on the screen they trail those of Qwen3.6 and Gemma-4.
Nemotron-3 hears the lecture too and gains far less from it.
Qwen3.6 and Gemma-4 make the most of seeing: their summaries answer more than three quarters of the key points on the screen, though fewer than half of its details.
EXAONE-4.5 has the lowest totals.

\begin{figure*}[t]
\centering\includegraphics[width=\textwidth]{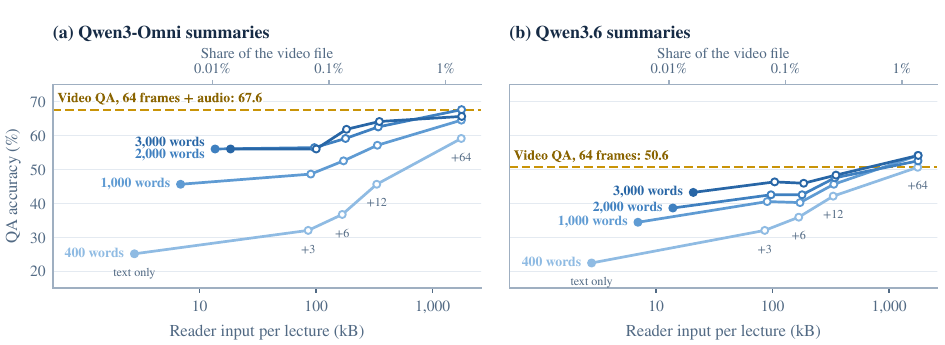}
\caption{How close a summary comes to the video as it grows. Gold: Video QA, the accuracy of (a) Qwen3-Omni and (b) Qwen3.6 when they answer from the video, given as 64 frames (with the audio in a). Blue: their Planned summaries, read by Qwen3.6. Each line is one requested length in words, and the points along it add 0 (filled), 3, 6, 12, and 64 evenly spaced frames; with 64, the reader has every frame of Video QA. The horizontal axis is the median input size per lecture, and the top axis gives it as a share of the median video file. Results are on \vnLenN{} questions about \vnLenLec{} of the lectures; the 3,000-word summaries of Qwen3-Omni have a median of \flOmThreeWords{} words.}
\label{fig:cost}
\end{figure*}
\subsection{Speech survives when the model takes notes}
\label{sec:excerpt}\label{sec:planning}
Speech is lost in two places: before the model writes, and while it writes.
Vision-only models never receive it, so their summaries cannot keep it, whichever way they write (Table~\ref{tab:input}).
Omni models do hear it, but with Direct more than half of what they can answer about it is gone once they have written the summary (Section~\ref{sec:gap}): hearing a lecture is not enough for its speech to reach the summary.

What helps is a step between hearing and writing.
With Planned, a model divides the lecture into parts and takes notes on each before it writes (Section~\ref{sec:writing}), and omni models then solve \lsAvOwnPlAud\% of the Audio questions instead of \lsAvOwnDrAud\%, from a summary of the same length.
The price is more model calls, one to divide the lecture and one for each part (Appendix~\ref{app:prompts}).
The gain comes from taking notes on each part and not from hearing more, since it is as large on lectures short enough for both ways of writing to hear in full (Appendix~\ref{app:effects}), and it reaches details as well as key points (Table~\ref{tab:main}).
Planning thus does what we expected where a single pass drops what the model has heard.
It does not help every model, though: over all questions Planned leads Direct by \mg{\vfaPDJF} points, but Qwen3.6 and Gemma-4 stay level (Appendix Table~\ref{tab:v3f_pd}).

With notes, a summary can even keep more of the speech than a transcript excerpt of the same length, though only the Planned summaries of Qwen3-Omni do so (\vfaOGAudioOmni\% against \lsExAud\%).
Over all questions Planned summaries lead the excerpt by \mg{\vfPlannedVsAsr} points, though not on Korean lectures, on those under 20 minutes, or at 3,000 words (Appendices~\ref{app:effects} and~\ref{app:length}).

\begin{table}[t]
\centering\small
\setlength{\tabcolsep}{3pt}
\begin{tabular*}{\columnwidth}{@{\extracolsep{\fill}}lrrrrl@{}}
\toprule
Questions & $n$ & Text & Unif. & Sel. & Sel.\ $-$ Text\\
\midrule
Audio & 255 & 24.3 & 26.7 & 26.5 & +2.2 [1.4, 3.0]\\
Visual, text & 186 & 39.7 & 47.1 & 48.2 & +8.5 [6.5, 10.6]\\
Visual, picture & 27 & 16.4 & 28.1 & 31.1 & +14.7 [8.0, 21.9]\\
Mixed & 155 & 4.7 & 8.2 & 10.3 & +5.6 [4.0, 7.3]\\
Either & 406 & 49.6 & 53.9 & 52.6 & +3.1 [2.3, 3.9]\\
\midrule
All & 1,038 & 33.8 & 38.2 & 38.3 & +4.5 [3.9, 5.2]\\
\bottomrule
\end{tabular*}
\caption{Accuracy (\%) on Planned summaries read as prose (Text), with evenly spaced frames (Unif.), and with the frames the summarizer selected (Sel.), averaged over five summarizers and five readers. The last column gives points with 95\% intervals.}
\label{tab:frames}
\vspace{-9pt}
\end{table}

\subsection{Frames keep what words cannot}
\label{sec:which}\label{sec:selection}
The screen is lost for another reason: some of what it shows cannot be put into words.
Prose answers \hdVpText\% of the questions about pictures, and a few frames beside it nearly double this to \hdVpSel\%, the largest gain of any type (Table~\ref{tab:frames}).
The selected frames raise the score of every summary for every reader, by \mg{\vfPlannedGainFig} points on average with Planned and \mg{\vfDirectGainFig} with Direct.
The frames have to come from the lecture, as those of another one add only \mg{\vxIrRT} points (Appendix~\ref{app:controls}).
Which of its frames they are hardly matters: evenly spaced ones do as well as those that the model selects.

\paragraph{Mixed questions stay hard.}
Questions that need speech and screen together stay low even with frames (\hdMixPl\%).
But omni models do no better with the video in view (\ocMixedVideoAV\%), so these questions are hard in themselves and not because of the summary.
\section{Analysis and Validation}
\label{sec:analysis}

\subsection{Words and frames together bring a summary close to the video}
\label{sec:budget}
A one-pass summary loses more than its length requires (Section~\ref{sec:gap}), but the length costs something too.
We now relax it and ask how much a summary has to hold before its reader answers nearly as well as a model that has the video.
We add words and frames to the summaries of one omni and one vision-only model, Qwen3-Omni and Qwen3.6 (Figure~\ref{fig:cost}).
The gold lines mark the target: the accuracy of the model that wrote the summary when it answers from the video, which it receives as 64 frames, with the audio for Qwen3-Omni.

With 1,000 words and no frames, the summaries reach about two thirds of that accuracy.
Adding only words or only frames closes part of the gap: a request for 3,000 words brings them to \bgOmThreeText\% of it for Qwen3-Omni and \bgQsThreeText\% for Qwen3.6, and twelve frames beside the 1,000 words to \bgOmOneTwelve\% and \bgQsOneTwelve\%.
With both, they reach \bgOmThreeTwelve\% of it for either model, at about \bgShareBoth\% of the size of the video file.
Section~\ref{sec:selection} leads us to expect this: frames keep what words cannot, so a small summary needs both to come close.

Words are the cheaper of the two (\flOmThreeTextKB{} for the 3,000-word text of Qwen3-Omni, \flOmOneTwelveKB{} for 1,000 words with twelve frames), but models often stop short of the length they are asked for (Appendix Table~\ref{tab:v3f_lenctl}).
More space helps a transcript excerpt even more, so summarizing pays off most when space is short: at 3,000 words with twelve frames, the excerpt scores \vyLAsrThreeTwelve\%, above the average Planned summary of the five models (\vyLPlThreeTwelve\%; Appendix Table~\ref{tab:v3f_frames}), though below those of Qwen3-Omni (\flOmThreeTwelve\%, Figure~\ref{fig:cost}).

\subsection{The main finding holds in both languages and with human labels}
\label{sec:robust}
\begin{table}[t]
\centering\small
\setlength{\tabcolsep}{3.6pt}
\begin{tabular*}{\columnwidth}{@{\extracolsep{\fill}}ll rr rrr@{}}
\toprule
 & & & & \multicolumn{3}{c}{AV $-$ V}\\
\cmidrule(l){5-7}
Lectures & Mode & AV & V & Total & Audio & Visual\\
\midrule
English & Direct & \ccGDrEnOmni & \ccGDrEnSees & \textbf{\ccGDrEnAll} & \textbf{\ccGDrEnAud} & \textbf{\ccGDrEnVis}\\
 & Planned & \ccGPlEnOmni & \ccGPlEnSees & \textbf{\ccGPlEnAll} & \textbf{\ccGPlEnAud} & \textbf{\ccGPlEnVis}\\
\addlinespace[1.5pt]
Korean & Direct & \ccGDrKoOmni & \ccGDrKoSees & \textbf{\ccGDrKoAll} & \textbf{\ccGDrKoAud} & \textbf{\ccGDrKoVis}\\
 & Planned & \ccGPlKoOmni & \ccGPlKoSees & \textbf{\ccGPlKoAll} & \textbf{\ccGPlKoAud} & \textbf{\ccGPlKoVis}\\
\bottomrule
\end{tabular*}
\caption{Accuracy (\%) of omni (AV) and vision-only (V) summaries by lecture language, and the difference in points. Bold: the 95\% interval excludes zero. Appendix Table~\ref{tab:v3f_lang} lists every model.}
\label{tab:langgroup}
\end{table}

\paragraph{The main finding.}
The drop of Section~\ref{sec:gap} holds in both languages: from the video to their own Direct summaries, omni models fall from \lsDropVidEn\% to \lsDropDrEn\% of the Audio questions on English lectures and from \lsDropVidKo\% to \lsDropDrKo\% on Korean ones.
Nor does it come from questions that can be guessed: on those that no reader can solve without the lecture, they fall from \lsDropVidNb\% to \lsDropDrNb\%.

\paragraph{Languages.}
How the two groups compare does depend on the language (Table~\ref{tab:langgroup}).
With Direct, omni models lead by \ccGDrEnAllAbs{} points on English lectures and trail by \ccGDrKoAllAbs{} on Korean ones.
Their lead on Audio questions is much smaller in Korean (\ccGDrKoAudAbs{} against \ccGDrEnAudAbs{} points), where Nemotron-3 solves few of them even from the video (\lsNemoVidKo\%) and its summaries do no better on speech than those of vision-only models.
In both languages, however, omni models lead on Audio and trail on Visual questions.
And in neither language do their Direct summaries keep more of the speech than the transcript excerpt (\lsDrExEn{} points \lsDrExEnCI{} in English, \lsDrExKo{} \lsDrExKoCI{} in Korean).

\paragraph{Readers and questions.}
Between Qwen3-Omni and Qwen3.6, whose Direct totals are close as well, the differences on speech and on the screen appear for every reader and on the \ccFailN{} questions that no reader can solve without the lecture, and frames and planning still help when any one of the five models is left out (Appendices~\ref{app:effects} and~\ref{app:validity}).

\paragraph{Key points and details.}
Models reading their own Planned summary solve \ccImpKey\% of the key points and \ccImpDet\% of the details, but most of this difference comes from the questions and not from the summaries.
Key points are easier to guess from their options and seldom need both channels.
Once we account for both, it shrinks to \ocImpStdNoShort{} points, and its interval includes zero (Appendix~\ref{app:validity}).

\paragraph{Human check.}
\label{sec:human}
\newcommand{\haN}{80}
\newcommand{\haOk}{79}
\newcommand{\haOutN}{37}
\newcommand{\haWinN}{43}
\newcommand{\haNeedAgree}{64}
\newcommand{\haNeedN}{75}
\newcommand{\haImpAgree}{63}
\newcommand{\haImpN}{79}
\newcommand{\haUnsure}{four}
\newcommand{\haEitherN}{29}
\newcommand{\haEitherEither}{25}
\newcommand{\haEitherSpeech}{3}
\newcommand{\haMainN}{50}
\newcommand{\haMainAsDetail}{one}
\newcommand{\haDetailN}{29}
\newcommand{\haDetailAsMain}{15}
\newcommand{\haKindN}{35}
\newcommand{\haKindAgree}{31}
\newcommand{\haA}{100}
\newcommand{\haAOk}{86}
\newcommand{\haANogr}{13}
\newcommand{\haAMulti}{one}
\newcommand{\haAFlag}{14}
\newcommand{\haAOutN}{40}
\newcommand{\haAWinN}{30}
\newcommand{\haLinkN}{30}
\newcommand{\haAOutFlag}{four}
\newcommand{\haAWinFlag}{two}
\newcommand{\haLinkFlag}{eight}
\newcommand{\haANeedAgree}{57}
\newcommand{\haANeedN}{86}
\newcommand{\haAImpAgree}{62}
\newcommand{\haAEitherN}{24}
\newcommand{\haAEitherSpeech}{12}
\newcommand{\haWeightedA}{11.7}
\newcommand{\haM}{176}
\newcommand{\haAB}{four}
\newcommand{\haMFlag}{15}
\newcommand{\haWeighted}{8.5}
\newcommand{\humanEvalTable}{%
\begin{table}[t]
\centering\small
\setlength{\tabcolsep}{4pt}
\begin{tabular*}{\columnwidth}{@{\extracolsep{\fill}}lrrr@{}}
\toprule
Judgment & Agree & Judged & Rate (\%)\\
\midrule
Keyed answer correct & 79 & 80 & 98.8\\
Evidence type as labeled & 64 & 75 & 85.3\\
Importance as labeled & 63 & 79 & 79.7\\
\bottomrule
\end{tabular*}
\caption{Question audit. An annotator who is not an author judges whether the keyed answer is correct, which evidence the question needs, and whether it concerns a key point; the last two are compared with the benchmark labels on questions with a correct key. The evidence row leaves out \haUnsure{} questions for which the annotator is unsure.}
\label{tab:humaneval}
\end{table}}

An annotator who is not an author finds the keyed answer correct for \haOk{} of \haN{} questions and agrees with our evidence type for \haNeedAgree{} of \haNeedN{} and with our importance label for \haImpAgree{} of \haImpN{} (Appendix Table~\ref{tab:humaneval}).
This sample leaves out the separately written Mixed questions, which an earlier check by an author flags as unsupported or ambiguous more often than the others (Appendix~\ref{app:construction}).
The main finding also holds with the labels of these two people in place of ours: where only the speech is needed, omni models solve \lsDropVidHu\% of the questions from the video but only \lsDropDrHu\% from their own Direct summary (Appendix~\ref{app:validity}).

\begin{figure}[t]
\centering\includegraphics[width=\columnwidth]{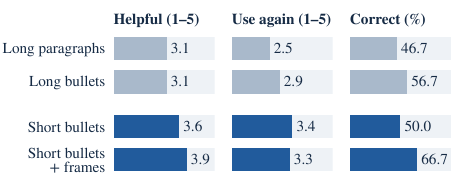}
\caption{Human evaluation of four types of summary by Qwen3-Omni, two long (about 1,630 \emph{eojeol}) and two short (about 730), with ten participants. Helpful: how much the summary helped with the questions. Use again: how much the participant would like to use such a summary again for studying. Correct: questions answered correctly, of 30 answers per type.}
\label{fig:people}
\end{figure}

\paragraph{Human evaluation.}
Lecture summaries are also read by people, so we ask whether those that score higher with models serve human readers better as well.
Ten participants each read summaries of five Korean lectures without seeing the lectures, one of each type in Figure~\ref{fig:people}, and every type was read by two participants for each lecture.
They had four minutes per lecture to read the summary and answer three questions with eight options each, with the summary in view, and then rated it.
The two types with frames are modeled on the two ends of Table~\ref{tab:main}, the highest-scoring setup (Qwen3-Omni with Planned) and the lowest-scoring one (EXAONE-4.5 with Direct).
With people, they come out in the same order as with models: participants answered 20 of 30 questions from the former and 6 of 30 from the latter ($p=0.008$, exact sign-flip test over participants), and rated the former as more helpful (3.9 against 2.7, $p=0.016$).

The other three types, also by Qwen3-Omni, vary the format and the length.
Long summaries in bullets gave more correct answers than those in paragraphs (56.7\% against 46.7\%).
They also gave slightly more than short bullets (50.0\%), yet participants rated the short ones as more helpful (3.6 against 3.1) and were more willing to use them again (3.4 against 2.9).
More text can thus answer more questions and still seem less helpful to the person who reads it.
Frames add information without more text: with them, the short bullets gave the most correct answers (66.7\%) and had the highest rating of help (3.9), at less than half the length of the long ones.
Model readers show a similar pattern, as 1,000 words with twelve frames bring them about as close to the video as 3,000 words without frames (\bgOmOneTwelve\% against \bgOmThreeText\% of its accuracy for Qwen3-Omni; Section~\ref{sec:budget}).
These results suggest that a short, structured summary with a few frames can serve people well.

\section{Conclusion}
A good lecture summary keeps both what was said and what was shown within a limited length.
\bench{} tests this by asking questions once the video is gone, and it shows that Video-LLMs make poor use of that length.
With the video, omni models answer most questions about the speech, yet their one-pass summaries keep no more of it than passages cut evenly from the transcript to the same length.
At the same length, the same models keep considerably more when they take notes on each part of the lecture before they write, and a few frames beside the text keep what words cannot.
With Qwen3-Omni, audio input, notes, and frames together give the best of our 1,000-word summaries, although even these answer fewer than half of the questions.
Because a total score does not tell whether the speech or the screen was lost, we recommend reporting the two separately.
How to keep more of a lecture in the same space remains an open problem.

\section*{Limitations}
We measure how much of a lecture a summary keeps, which is one part of what makes a summary useful.
The readers are models and the lectures are in English and Korean, so the results may differ for human readers and in other languages.
Our study with people (Section~\ref{sec:human}) is small, with ten participants and five Korean lectures, so we read its differences between long and short summaries as tendencies.
Two of the participants are authors who had seen the questions before; without them, the short summaries are still rated as more helpful (3.8 against 3.1), and accuracy is still similar (58.3\% against 52.1\%).
Models also write and label the questions, and people have checked a sample of them (Section~\ref{sec:human}).
Most mixed questions were written in a separate step (Section~\ref{sec:construction}), which may also affect how hard they are.
Some questions can be guessed from their options, key points more often than details.
The models see samples of a lecture rather than all of it, and Qwen3-Omni receives shortened audio for some long lectures.
Planned differs from Direct in its notes, its division into parts, and the number of frames it sees, so its gain reflects all three together.

\makeatletter
\ifacl@anonymize\else\fi
\makeatother

\bibliography{refs}

\clearpage
\appendix
\section{Question Construction and Audit}
\label{app:construction}

\paragraph{Separating question origin from importance.}
The outline, window and linked-segment procedures define how a question is written.
Linked questions are the separately written Mixed questions of Section~\ref{sec:construction}; each is built on one linked segment (stage 5 of Table~\ref{tab:nextpipe}).
The final labels (stage 14) instead say which evidence the answer needs and whether it belongs in a short summary of the talk.
Of the 546 outline questions, \lbOutKey{} are labeled key points, as are \lbWinKey{} window questions and \lbLinkKey{} questions from linked segments.
Taking the outline questions as the key points and all others as details would therefore change the label of \lbRouteDiff{} questions.
We use the final labels throughout the main text.

\paragraph{Pipeline stages.}
Table~\ref{tab:nextpipe} lists the stages that produce the questions.
No model evaluated in the benchmark takes part in building them, although Qwen4 comes from the same family as Qwen3.6 and Qwen3-Omni.
Qwen4-35B-A3B reads the lectures, writes the outline and window questions, and runs the automated checks; Claude Opus~5.5 writes the linked questions; Kimi~K3.1~Pro marks the questions to select and reviews the answers; Qwen4 assigns the final labels.
The shortcut check, the rule checks and the answer review apply to every question, whichever model wrote it; the tag check removes only outline and window questions, and linked questions have their own admission rule (stages 7 and 12).

\begin{table*}[p]
  \centering
  \fontsize{8.3}{9.5}\selectfont
  \renewcommand{\arraystretch}{1.0}\setlength{\tabcolsep}{4pt}
  \begin{tabular}{@{}r p{0.12\textwidth} p{0.80\textwidth}@{}}
    \toprule
    & Model & What the stage does \\
    \midrule
    1 & ASR, Qwen4 & \textbf{Lecture selection.} Licenses and languages as in Section~\ref{sec:construction}. A lecture whose median Whisper log-probability over sampled windows is below $-0.5$ is dropped, and so is a lecture whose outline (stage 3) cannot be made. \\
    2 & ASR, Qwen4 & \textbf{Materials.} Transcript with Whisper large-v3-turbo \citep{radford2023robust}. For every window, 32 frames spaced evenly, and Qwen4's reading of the on-screen text from larger frames taken at a fixed interval and right after each scene change (every 10 seconds and at most 24 frames for a window of up to 120 seconds; every 20 seconds and at most 32 frames for an outline paragraph); frames with repeated text are skipped. \\
    3 & Qwen4 & \textbf{Outline.} Qwen4 watches the whole lecture (768 frames sampled evenly) with the full transcript and writes a one-line gist and a list of paragraphs, each with its time range, a title, and one or two key lines that leave out examples and numbers. The outline is shared by the later stages. \\
    4 & Qwen4 & \textbf{Outline and window questions.} \emph{Outline questions}: for every key line, Qwen4 finds the 90 seconds that support it and, from their transcript, screen text, and 32 frames, writes a question whose answer is that line; the distractors are other key lines of the same lecture, rewritten to fit the question. \emph{Window questions}: windows of 90 seconds centered on points spaced evenly over each lecture, each with a planned information path (speech, screen text, or picture), from the same materials. Every question has eight options of the same kind, length, and style, and the generator is asked not to make the answer the longest one. A question never refers to its own position (``this part''), because the reader sees only a summary of the whole lecture. The generator also gives the times of its speech and screen evidence. \\
    5 & Claude Opus~5.5 & \textbf{Mixed questions.} These questions are written in \emph{linked segments}, chosen differently from the windows of stage 4: Qwen4 reads a timeline of the whole lecture (transcript and screen text in time order) and marks up to four segments of 20 to 120 seconds in which the screen shows several items of the same kind and the speaker singles out one of them in words; we use the first segment of each lecture. Claude Opus~5.5 receives the transcript, the screen text, and 32 frames of the segment and writes one question in which the speech only identifies the item, while the answer and the distractors come from the screen. It then tries the question with the transcript alone and with the frames alone, rewrites it once if either is enough, and gives the times of the speech and screen evidence. \\
    6 & Qwen4 & \textbf{Shortcut check and rewrite.} As in Section~\ref{sec:construction}, with two more trials if the first two disagree. A shortcut is rewritten once, by Qwen4 (outline and window questions) or Opus (Mixed questions), and checked again. \\
    7 & Qwen4 & \textbf{Provisional tags.} The window's transcript ($S$), the screen text of stage 2 ($O$), the 32 frames ($F$), and the transcript with the frames ($SF$) are each tried in two option orders. A question is tagged Either if $S$ succeeds together with $O$ or $F$, Audio if only $S$ does, Visual-text if $O$ does without $S$, Visual-picture if only $F$ does, and Mixed if only $SF$ does. An outline or window question that no condition answers is removed. \\
    8 & Code, Qwen4 & \textbf{Rule checks.} These remove Korean questions with Chinese characters, answers that the materials do not support, and questions whose evidence times are missing, outside the window, or without spoken words. \\
    9 & Code, Qwen4 & \textbf{Evidence times and duplicates.} Every question carries the times of its speech and screen evidence. Among questions of the same lecture whose evidence intervals overlap or whose answers are the same, Qwen4 judges whether they ask for the same information, and the code keeps one: a Mixed question over an outline question over a window question. \\
    10 & Kimi~K3.1~Pro & \textbf{Key marks for the selection.} One call per lecture with the text the speaker wrote (abstract, description, chapter titles), up to ten frames of slides that state the structure of the talk (agenda, summary, conclusion; found by Qwen4), the full transcript, and the candidate questions. For each question the judge says, with a quotation, whether the abstract, description, or chapters contain the content of the answer, whether a structure slide contains it, and whether it would belong in a short summary of the whole lecture. A question is \emph{grounded key} if the speaker's text or a structure slide contains the answer, \emph{model-only key} if neither does but it belongs to the main points of the outline or to a short summary, and \emph{detail} otherwise. \\
    11 & Code & \textbf{Selection.} The code keeps every grounded key question and every Mixed question that passed stages 6 to 9. In every lecture whose three thirds each still have a key question, it keeps one outline question per third; every other lecture keeps one outline question; and window questions are added in rotation over the tags. \\
    12 & Kimi~K3.1~Pro & \textbf{Answer review.} Kimi reviews each selected question once with the window's transcript (with context on each side), 12 frames, and the screen text, and gives an answer verdict: correct, wrong key, several options correct, none correct, or bad premise. Only questions judged correct are kept. For a Mixed question, the same call also says whether the speech alone or the screen alone is enough (yes, likely, or no). A Mixed question is kept if neither alone is enough, if one alone is only likely enough, or if the tag check found that only $SF$ answers it. \\
    13 & Code & \textbf{Final set.} Questions of lectures whose audio is poor, and a few questions removed by hand because the screen text was misread, are dropped. \\
    14 & Qwen4 & \textbf{Final labels.} \emph{Evidence}: with the question, its options, and the keyed answer, Qwen4 receives the transcript of the window and up to six frames, those of the screen evidence at a width of 1,280 pixels and the others at 960. It says whether the answer is uniquely supported; whether the speech alone identifies it, with a quotation; whether the screen alone does, as text or as a picture that has to be interpreted; and, if neither is enough, whether the two together do. A question that comes out as Audio is judged once more from the frames alone and becomes Either if they are enough, which happens for 127 questions. \emph{Importance}: Qwen4 receives the title, the speaker's description and chapters, the full transcript, the frames of the window, the question, and its answer, and says whether the answer is essential, supporting, or incidental for a one-page illustrated summary of 700 to 1,000 words with four to six figures. Essential and supporting questions are key points, incidental ones details. The \lbNone{} questions whose answer is not uniquely supported have no evidence type. \\
    15 & People & \textbf{Human check.} A sample of the final questions with the model labels hidden, covering the answer, the evidence type, and the importance label (Section~\ref{sec:human}). \\
    \bottomrule
  \end{tabular}
  \caption{Question-building pipeline. $S$, $O$, $F$ and $SF$ are the four views of a source segment used by the tag check.}
  \label{tab:nextpipe}
\end{table*}

\paragraph{Source checks.}
For outline and window questions, we discard items that the source checker cannot answer from any of the tested views of the interval.
We check whether the claimed evidence occurs within the time window and whether a claimed speech interval contains words.
When candidates from one lecture share an answer or have overlapping evidence times, the construction model compares them for redundancy.
For the final review the reviewer receives the transcript with surrounding context, screen text and twelve frames.
For linked questions it also judges whether the speaker or the screen alone identifies the answer.
The linked route includes cases supported by the combined-input test as well as cases retained on model review: of the 168 linked questions, the reviewer judges for \ocLinkReview{} that neither channel alone suffices and for \ocLinkLikely{} that one channel is at most likely to suffice, and \ocLinkSolver{} are kept because only the combined input answers them in the source check.
Of the \ocMixedN{} questions labeled Mixed in the end, \ocMixedLinked{} come from this route and \ocMixedOther{} from the other two.
Of the other \lbLinkOther{} linked questions, \lbLinkSingle{} are labeled with a single channel and \lbLinkNone{} as unsupported.
The Mixed label is an operational classification, not a proof that every possible reader needs both channels.

\paragraph{Limits of the construction.}
Only the generator writes the outline, so an error in it can carry into the outline questions.
The generator also assigns the final labels, so one misreading of the lecture can affect a question and its label alike.
The same reading of the screen text that supports question writing also feeds the review, so a misread of the screen can pass it.
We do not write questions whose answer must be gathered from several places in the lecture.
Linked questions come from a different writer and from segments chosen in a different way, which is one reason we report Mixed questions separately.

\begin{figure*}[t]
\centering\includegraphics[width=\linewidth]{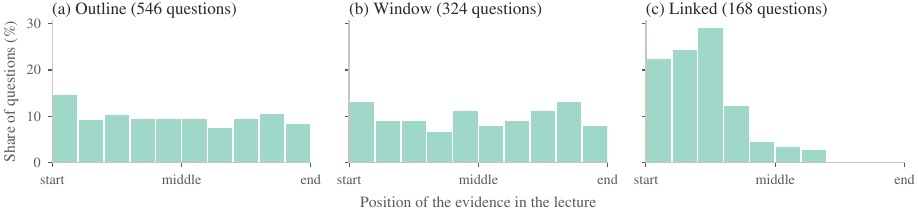}
\caption{Position of the evidence interval within its lecture, by generation route. Each bar covers one tenth of the lecture and gives the share of the route's questions whose interval midpoint falls there.}
\label{fig:time}
\end{figure*}

\humanEvalTable
\paragraph{Human audit.}
The audit of Section~\ref{sec:human} covers \haOutN{} outline and \haWinN{} window questions, each from a different lecture, half of them in each language.
The sample takes 20 questions from each evidence type other than Mixed and is balanced over importance, both under a first version of the final labels, and it leaves out the questions that these labels mark as unsupported.
That version did not yet judge Audio questions from the frames alone, a step that moved 11 of the audited questions from Audio to Either.
The annotator sees the frames and transcript of the source segment with the keyed answer marked, and says for speech and for the screen whether it suffices alone.
Importance is rated on three levels, of which we count the upper two as key points.
Model labels appear only after each question is completed, and for evidence and importance we use the answers given before that.
Of the \haEitherN{} audited questions labeled Either, the annotator judges \haEitherEither{} answerable from either channel and \haEitherSpeech{} from speech alone.
For importance, \haMainAsDetail{} of the \haMainN{} questions labeled key points is judged a detail, and \haDetailAsMain{} of the \haDetailN{} labeled details are judged key points.

\paragraph{Earlier audit by an author.}
Before this audit, an author judged \haA{} questions: \haAOutN{} outline, \haAWinN{} window and \haLinkN{} linked questions, half of them in each language.
The keyed answer is correct for \haAOk{} of them, is not supported by the source segment for \haANogr{}, and is one of two correct options for \haAMulti.
The \haAFlag{} flagged questions are \haAOutFlag{} outline, \haAWinFlag{} window and \haLinkFlag{} linked questions.
On the questions with a correct key, the author's evidence type matches our label for \haANeedAgree{} of \haANeedN{} and the importance label for \haAImpAgree; of the \haAEitherN{} questions labeled Either, the author judges \haAEitherSpeech{} answerable from speech alone.
Weighting the three routes by their share of the benchmark gives an estimate of \haWeightedA\% flagged questions from the author's sample and \haWeighted\% from both audits together.

\paragraph{Provisional and final labels.}
The final labels agree with people more often than the marks of stages 7 and 10.
On the same questions, those match the annotator on \lbProvNeed{} of \haNeedN{} evidence types and \lbProvImp{} of \haImpN{} importance labels, and the author on \lbProvANeed{} and \lbProvAImp{} of \haANeedN.
We chose the final labels with these numbers in view, so the agreement rates in Section~\ref{sec:human} slightly favor them.
Table~\ref{tab:labelsets} gives the main contrasts under both sets: every contrast whose interval excludes zero keeps its sign, and no interval gains or loses zero.
Two adjusted importance comparisons of Appendix~\ref{app:validity} do depend on the labels: with the provisional ones, the gap between key points and details with both adjustments is \lbProvStdNoShort{} points \lbProvStdNoShortCI, and the difference in loss with the common mix is \lbProvLossStd{} \lbProvLossStdCI.

\begin{table}[t]
\centering\footnotesize\setlength{\tabcolsep}{2pt}
\begin{tabular*}{\linewidth}{@{\extracolsep{\fill}}lrr@{}}
\toprule
Comparison & Provisional & Final\\
\midrule
Pair, Audio & 16.2 [10.6, 21.9] & 17.3 [11.9, 22.7]\\
Pair, Visual & 16.8 [10.0, 23.8] & 18.5 [12.0, 25.2]\\
Audio loss, Direct & 11.7 [3.3, 20.0] & 14.8 [7.2, 22.3]\\
Audio loss, Planned & 6.1 [$-$2.2, 14.4] & 5.4 [$-$2.2, 12.9]\\
Planning, AV, Audio & 12.8 [8.5, 17.0] & 13.6 [9.4, 18.2]\\
Planning, V, Audio & 1.1 [$-$0.5, 2.7] & 0.9 [$-$0.6, 2.3]\\
Frames, picture & 14.9 [9.6, 20.6] & 14.7 [8.0, 21.9]\\
Selection, Mixed & 2.0 [0.7, 3.3] & 2.1 [0.7, 3.5]\\
Selection, Either & $-$1.1 [$-$2.1, $-$0.2] & $-$1.3 [$-$2.2, $-$0.4]\\
Key $-$ detail & 23.9 [20.1, 27.7] & 23.2 [19.3, 27.0]\\
Key $-$ detail, loss & 0.6 [$-$2.6, 3.8] & $-$1.7 [$-$4.7, 1.4]\\
\bottomrule
\end{tabular*}
\caption{Main contrasts under the provisional tags and key marks (stages 7 and 10 of Table~\ref{tab:nextpipe}) and under the final labels, in points with 95\% intervals. Pair: lead of Qwen3-Omni over Qwen3.6 on Audio questions and of Qwen3.6 over Qwen3-Omni on Visual ones, multimodal Direct summaries. Audio loss: loss of the AV models from the video to their own summary, Audio minus Visual questions. Planning: Planned minus Direct on Audio questions. Frames: Selected minus Text on Visual-picture questions. Selection: Selected minus Uniform. Key $-$ detail: accuracy of a model on its own Planned summary, and its loss from the video.}
\label{tab:labelsets}
\end{table}

\paragraph{Position of the evidence.}
Figure~\ref{fig:time} shows where the evidence interval of each question lies in its lecture.
Outline and window questions cover the whole lecture.
Linked questions concentrate early: 135 of the 168 intervals start within the first ten minutes, and none has its midpoint in the last 30\% of the lecture.
Evidence type and position in the lecture are therefore not independent in this set.

\paragraph{Residual cues without the lecture.}
\label{sec:blind}
The construction checks do not rule out other models exploiting cues in the choices.
In a separate forced-choice test, the five readers solve \vfShortcutMin{}--\vfShortcutMax\% of questions using just the question and options.
Both orders are available for all \hdBlPairs{} reader--question pairs, of which \hdBlSolved{} are solved.
A simple rule that always chooses the longest option and breaks ties by position succeeds on 205 questions (19.7\%) across both orders.
The two orders contain the same options.
Independent uniform guesses would succeed twice with probability $1/64$, whereas a reader choosing one option at random and keeping its content across orders would succeed with probability $1/8$.
We therefore report observed results without context and examine a subset on which all readers fail (Section~\ref{sec:robust}).
We retain the full set for the primary comparisons.

\paragraph{Choices and answer positions.}
In the forward order, the counts of correct answers in positions A through H are 143, 142, 141, 110, 129, 130, 109 and 134.
Always choosing the same letter therefore cannot succeed in both orders.
We found repeated incorrect option strings in three items.
Removing these items leaves the difference between Planned summaries and the ASR excerpt with frames at \hdDupNo{} points.

\section{Additional Contrasts}
\label{app:effects}
\begin{table}[t]\centering\small\setlength{\tabcolsep}{4pt}
\begin{tabular}{@{}lrrrr@{}}\toprule
Summarizer & Planned & Direct & $\Delta$ & 95\% CI \\
\midrule
Qwen3-Omni & 47.8 & 37.9 & +9.9 & [+7.1, +12.7] \\
Nemotron-3 & 35.1 & 31.4 & +3.7 & [+1.0, +6.3] \\
Qwen3.6 & 39.1 & 40.8 & $-$1.7 & [$-$3.7, +0.3] \\
Gemma-4 & 42.3 & 41.6 & +0.7 & [$-$1.3, +2.6] \\
EXAONE-4.5 & 27.2 & 22.0 & +5.2 & [+3.2, +7.3] \\
\midrule
Mean of five & & & +3.6 & [+2.4, +4.7] \\
\bottomrule\end{tabular}
\caption{Planned versus Direct at a shared length target (\%, five-reader mean, with selected frames, \vfItems{} questions). $\Delta$: Planned minus Direct with a lecture-level bootstrap interval.}\label{tab:v3f_pd}
\end{table}

\begin{table*}[t]\centering\small\setlength{\tabcolsep}{2.3pt}
\begin{tabular}{@{}lrrrrrrrrrrrr@{}}\toprule
 & \multicolumn{6}{c}{English lectures} & \multicolumn{6}{c}{Korean lectures} \\
\cmidrule(lr){2-7}\cmidrule(l){8-13}
Summary & Audio & V-text & Picture & Mixed & Either & All & Audio & V-text & Picture & Mixed & Either & All \\
$n$ & 186 & 111 & 13 & 105 & 190 & 614 & 69 & 75 & 14 & 50 & 216 & 424 \\
\midrule
Qwen3-Omni & 54.2 & 52.3 & 49.2 & 16.4 & 67.9 & 51.1 & 51.3 & 40.3 & 28.6 & 5.2 & 51.0 & 43.0 \\
Nemotron-3 & 48.2 & 45.9 & 16.9 & 8.4 & 61.3 & 44.1 & 9.3 & 25.9 & 18.6 & 3.2 & 29.4 & 22.0 \\
Qwen3.6$^\dagger$ & 15.6 & 59.5 & 32.3 & 15.2 & 64.0 & 38.9 & 16.2 & 53.3 & 27.1 & 3.2 & 51.0 & 39.3 \\
Gemma-4$^\dagger$ & 14.5 & 65.8 & 55.4 & 16.0 & 70.8 & 42.4 & 17.4 & 48.0 & 34.3 & 7.6 & 56.6 & 42.2 \\
EXAONE-4.5$^\dagger$ & 10.0 & 44.3 & 36.9 & 9.1 & 49.2 & 28.9 & 11.3 & 34.4 & 14.3 & 3.6 & 31.3 & 24.8 \\
\midrule
ASR excerpt (+Unif.) & 33.8 & 31.5 & 30.8 & 11.6 & 49.1 & 34.0 & 48.4 & 22.7 & 22.9 & 5.6 & 41.1 & 34.2 \\
\bottomrule\end{tabular}
\caption{Accuracy (\%) by language and question type for each Planned summary with selected frames (five-reader mean) and for the evenly spaced ASR excerpt with evenly spaced frames. $^\dagger$Vision-only summarizer.}\label{tab:v3f_lang}
\end{table*}

\begin{table*}[t]
\centering\small
\setlength{\tabcolsep}{4pt}
\begin{tabular}{@{}ll rrrr rrrr@{}}
\toprule
 & & \multicolumn{4}{c}{Direct} & \multicolumn{4}{c}{Planned}\\
\cmidrule(lr){3-6}\cmidrule(l){7-10}
Summarizer & In & Text & +Uniform & +Selected & $\Delta_{\rm ASR}$ & Text & +Uniform & +Selected & $\Delta_{\rm ASR}$\\
\midrule
Qwen3-Omni & AV & 32.0 & 37.7 & 37.9 & \textbf{+3.9} & 43.0 & 48.0 & 47.8 & \textbf{+13.7}\\
Nemotron-3 & AV & 26.8 & 33.4 & 31.4 & $-$2.7 & 31.1 & 35.1 & 35.1 & +1.0\\
\midrule
Qwen3.6 & V & 35.7 & 39.4 & 40.8 & \textbf{+6.7} & 35.6 & 39.3 & 39.1 & \textbf{+5.0}\\
Gemma-4 & V & 37.2 & 40.5 & 41.6 & \textbf{+7.6} & 37.9 & 41.5 & 42.3 & \textbf{+8.2}\\
EXAONE-4.5 & V & 16.5 & 23.9 & 22.0 & \textbf{$-$12.1} & 21.4 & 27.3 & 27.2 & \textbf{$-$6.9}\\
\midrule
Mean &  & 29.6 & 35.0 & 34.7 & +0.7 & 33.8 & 38.2 & 38.3 & \textbf{+4.2}\\
\midrule
ASR excerpt, evenly spaced & & 26.0 & 34.1 & -- & -- & & & &\\
ASR excerpt, TextRank & & 22.3 & 31.4 & -- & -- & & & &\\
\bottomrule
\end{tabular}
\caption{Accuracy (\%) of every summarizer under the three inputs, averaged over five readers. $\Delta_{\rm ASR}$ compares +Selected with the evenly spaced transcript excerpt with frames (34.1\%). Bold differences have pointwise 95\% intervals excluding zero.}
\label{tab:writers}
\end{table*}

\begin{table*}[t]
\centering\small
\setlength{\tabcolsep}{4.2pt}
\begin{tabular}{@{}lll rr @{\hspace{10pt}}rr@{}}
\toprule
 & & & \multicolumn{2}{c}{Prose $-$ excerpt} & \multicolumn{2}{c}{Planned $-$ Direct}\\
\cmidrule(lr){4-5}\cmidrule(l){6-7}
Model & Input & Mode & Audio & Visual & Audio & Visual\\
\textcolor{black!55}{Questions} &  &  & \textcolor{black!55}{255} & \textcolor{black!55}{213} & \textcolor{black!55}{255} & \textcolor{black!55}{213}\\
\midrule
Qwen3-Omni & AV & Direct & $-$3.8 [$-$9.9, +2.5] & \textbf{+16.0 [+10.6, +21.4]} &  & \\
 &  & Planned & \textbf{+16.2 [+9.6, +22.7]} & \textbf{+26.6 [+20.8, +32.7]} & \textbf{+20.1 [+13.8, +26.0]} & \textbf{+10.8 [+4.6, +16.8]}\\
\addlinespace[1.5pt]
Nemotron-3 & AV & Direct & $-$6.4 [$-$13.2, +0.5] & \textbf{+14.5 [+8.8, +20.5]} &  & \\
 &  & Planned & +1.0 [$-$6.5, +8.5] & \textbf{+17.1 [+11.0, +23.2]} & \textbf{+7.2 [+1.3, +13.2]} & +2.9 [$-$3.3, +9.2]\\
\midrule
Qwen3.6 & V & Direct & \textbf{$-$21.6 [$-$27.2, $-$15.9]} & \textbf{+33.4 [+27.2, +39.7]} &  & \\
 &  & Planned & \textbf{$-$21.5 [$-$27.2, $-$15.6]} & \textbf{+37.5 [+30.9, +43.9]} & $-$0.2 [$-$2.8, +2.2] & $-$0.5 [$-$5.8, +4.9]\\
\addlinespace[1.5pt]
Gemma-4 & V & Direct & \textbf{$-$22.7 [$-$28.2, $-$17.2]} & \textbf{+33.9 [+27.6, +40.2]} &  & \\
 &  & Planned & \textbf{$-$22.0 [$-$27.7, $-$16.2]} & \textbf{+37.5 [+30.9, +43.9]} & +1.0 [$-$1.2, +3.4] & +1.3 [$-$4.1, +6.7]\\
\addlinespace[1.5pt]
EXAONE-4.5 & V & Direct & \textbf{$-$28.3 [$-$33.6, $-$23.0]} & \textbf{+9.9 [+4.5, +15.5]} &  & \\
 &  & Planned & \textbf{$-$26.0 [$-$31.4, $-$20.4]} & \textbf{+15.4 [+9.5, +21.4]} & +1.8 [$-$0.4, +4.1] & \textbf{+11.0 [+5.7, +16.4]}\\
\bottomrule
\end{tabular}
\caption{Differences in accuracy (points, mean of five readers) on Audio and Visual questions, with 95\% intervals from a lecture-level bootstrap. Left: the prose of each summary against the evenly spaced transcript excerpt of the same length, both without frames. Right: Planned against Direct, both with their selected frames. Bold differences have intervals that exclude zero.}
\label{tab:source}
\end{table*}

\begin{table*}[t]
\centering\small\setlength{\tabcolsep}{4pt}
\begin{tabular*}{\textwidth}{@{\extracolsep{\fill}}lrrrrll@{}}
\toprule
Evidence & $n$ & Text & Uniform & Selected & Selected $-$ Text & Selected $-$ Uniform\\
\midrule
Audio & 255 & 24.3 & 26.7 & 26.5 & $+$2.2 [1.4, 3.0] & $-$0.2 [$-$0.7, 0.3]\\
Visual-text & 186 & 39.7 & 47.1 & 48.2 & $+$8.5 [6.5, 10.6] & $+$1.1 [$-$1.1, 3.4]\\
Visual-picture & 27 & 16.4 & 28.1 & 31.1 & $+$14.7 [8.0, 21.9] & $+$3.0 [$-$3.2, 10.0]\\
Mixed & 155 & 4.7 & 8.2 & 10.3 & $+$5.6 [4.0, 7.3] & $+$2.1 [0.7, 3.5]\\
Either & 406 & 49.6 & 53.9 & 52.6 & $+$3.1 [2.3, 3.9] & $-$1.3 [$-$2.2, $-$0.4]\\
\midrule
All & 1,038 & 33.8 & 38.2 & 38.3 & $+$4.5 [3.9, 5.2] & $+$0.1 [$-$0.6, 0.7]\\
\bottomrule
\end{tabular*}
\caption{Accuracy (\%) on Planned summaries by evidence type under the three inputs, averaged over five summarizers and five readers. The last two columns give the effect of adding the selected frames and of choosing them, in points with pointwise 95\% paired bootstrap intervals over lectures.}
\label{tab:effectsci}
\end{table*}

\begin{table*}[t]
\centering\small\setlength{\tabcolsep}{4pt}
\begin{tabular*}{\textwidth}{@{\extracolsep{\fill}}lrrrrll@{}}
\toprule
Evidence & $n$ & Text & Uniform & Selected & Selected $-$ Text & Selected $-$ Uniform\\
\midrule
Audio & 255 & 18.2 & 20.7 & 20.5 & $+$2.3 [1.7, 3.1] & $-$0.2 [$-$0.7, 0.3]\\
Visual-text & 186 & 34.2 & 43.2 & 42.8 & $+$8.6 [6.4, 10.9] & $-$0.4 [$-$3.5, 2.7]\\
Visual-picture & 27 & 12.7 & 23.9 & 28.3 & $+$15.6 [9.6, 21.4] & $+$4.4 [$-$0.8, 10.2]\\
Mixed & 155 & 3.3 & 7.0 & 9.8 & $+$6.6 [4.9, 8.3] & $+$2.8 [1.4, 4.3]\\
Either & 406 & 46.3 & 52.0 & 50.3 & $+$4.0 [3.2, 4.9] & $-$1.7 [$-$2.8, $-$0.7]\\
\midrule
All & 1,038 & 29.6 & 35.0 & 34.7 & $+$5.1 [4.5, 5.8] & $-$0.2 [$-$1.0, 0.5]\\
\bottomrule
\end{tabular*}
\caption{Accuracy (\%) on Direct summaries by evidence type, in the layout of Table~\ref{tab:effectsci}.}
\label{tab:bytype}
\end{table*}

\paragraph{Complete results by evidence and by pair.}
Table~\ref{tab:writers} lists every summarizer under the three inputs, and Table~\ref{tab:source} splits the comparison with the excerpt and the comparison of the two methods into speech and screen.
Table~\ref{tab:effectsci} gives the effects of adding and of choosing frames for Planned summaries with their intervals, and Table~\ref{tab:bytype} repeats it for Direct summaries.
On Planned summaries, selected frames raise accuracy on Mixed questions by \hdMixPick{} points \hdMixPickCI{} over evenly spaced ones and lower it on Either questions by \hdEiDrop{} points \hdEiDropCI: the choice of frames changes which questions are answered, and hardly how many.
On Planned summaries, moving from evenly spaced to selected frames turns \ccSwitch{} of the \ccSwitchN{} outcomes from incorrect to correct and \ccSwitchBack{} from correct to incorrect.
Selection helps the Direct summaries of Qwen3.6 (\ccPickDrQsix{} points \ccPickDrQsixCI) and Gemma-4 (\ccPickDrGemma{} \ccPickDrGemmaCI) and hurts those of Nemotron-3 (\ccPickDrNemo{} \ccPickDrNemoCI) and EXAONE-4.5 (\ccPickDrExa{} \ccPickDrExaCI).

\paragraph{Comparison with the transcript excerpt.}
The excerpt is a baseline without a summarizer.
We cut the ASR transcript of each lecture to the median length of its ten summaries, taking passages at evenly spaced times or by TextRank sentence ranking \citep{mihalcea2004textrank}, and pair it with as many evenly spaced frames as those summaries have at the median.
The main text uses the version with evenly spaced passages, which scores higher.
Table~\ref{tab:writers} compares each multimodal summary with the excerpt and its frames.
Judged by their 95\% intervals, six of the ten score above it, the two by Nemotron-3 are level with it, and the two by EXAONE-4.5 fall below it, with differences from \ccBestVsEx{} to \ccWorstVsEx{} points.
On average, Planned summaries lead the excerpt (\vfPlannedVsAsr{} points \vfPlannedVsAsrCI) and Direct summaries are level with it (\vfDirectVsAsr{} points \vfDirectVsAsrCI).
Without frames the differences are \vfPlannedVsAsrText{} \vfPlannedVsAsrTextCI{} and \vfDirectVsAsrText{} \vfDirectVsAsrTextCI, because the excerpt gains \ccExFrGain{} points from its frames, more than the summaries do.

As prose, all ten summaries beat the excerpt on Visual questions.
On Audio questions only the Planned summaries of Qwen3-Omni beat it (\ccOmniPlAud{} points \ccOmniPlAudCI).
On average over the two AV models, the Planned prose leads it on these questions (\ccAvPlAud{} points \ccAvPlAudCI) and the Direct prose does not (\ccAvDrAud{} points \ccAvDrAudCI).
On Visual-text questions, their Planned prose reaches \hdVtAv\% against \hdVtEx\% for the excerpt.

\paragraph{Language.}
On English lectures the Planned summaries of Qwen3-Omni score \ccOmniEn\% and those of Gemma-4 \ccGemmaEn\%, and on Korean lectures \ccOmniKo\% and \ccGemmaKo\% (Table~\ref{tab:v3f_lang}).
Qwen3-Omni leads by \ccOmniGemmaEn{} points on English \ccOmniGemmaEnCI{} and is level on Korean lectures (\ccOmniGemmaKo{} points \ccOmniGemmaKoCI), so its lead is \ccOmniGemmaLang{} points smaller on Korean \ccOmniGemmaLangCI.
Nemotron-3 falls from \ccNemoEn\% on English to \ccNemoKo\% on Korean lectures, and from \vfaNemoAudioEn\% to \vfaNemoAudioKo\% on Audio questions (Table~\ref{tab:v3f_lang}).

The two gaps of Section~\ref{sec:totals} hold in each language.
Qwen3-Omni minus Qwen3.6 with Direct is \lsPairAudEn{} points \lsPairAudEnCI{} on Audio and \lsPairVisEn{} \lsPairVisEnCI{} on Visual questions in English, and \lsPairAudKo{} \lsPairAudKoCI{} and \lsPairVisKo{} \lsPairVisKoCI{} in Korean.
Over all questions the difference is \lsPairEn{} points \lsPairEnCI{} in English and \lsPairKo{} \lsPairKoCI{} in Korean, so the two totals are close only when the languages are pooled.
Against the excerpt with frames, multimodal Planned summaries gain \lsExEn{} points \lsExEnCI{} on English lectures and are level on Korean ones (\lsExKo{} \lsExKoCI).

\paragraph{Lecture length.}
On the 47 lectures under 20 minutes, the excerpt with frames scores \hdShortEx\% and multimodal Planned summaries \hdShortPl\% (\ccShortAll{} points \ccShortAllCI).
On longer lectures the comparison shifts by \ccDurGap{} points toward Planned \ccDurGapCI, which leads by \hdMid{} points \hdMidCI{} on the 226 lectures from 20 to under 40 minutes and by \lsLongEx{} points \lsLongExCI{} on all lectures of 20 minutes or longer.

\paragraph{Planning by summarizer.}
Table~\ref{tab:v3f_pd} compares the two methods for each summarizer.
EXAONE-4.5 gains \mg{\lsPdExa} points overall and \mg{\ccPDVisExa} on Visual questions \ccPDVisExaCI, while the totals of Qwen3.6 and Gemma-4 stay level.

\paragraph{Planning and speech.}
The gain of the AV models from planning on Audio questions (Section~\ref{sec:planning}) comes neither from audio that Direct loses on long lectures nor from summary length.
On lectures of up to 40 minutes, for which Qwen3-Omni always receives the complete audio, planning adds \lsPdShort{} points \lsPdShortCI; where the Direct and the Planned summary are both within the length range, it adds \lsPdIn{} \lsPdInCI.

\paragraph{Without one model.}
We drop each of the five models in turn from both roles, which leaves 16 summarizer--reader pairs under each method.
Every time, adding frames improves accuracy in all \ccLooN{} combinations of pair and method, with a mean gain of \ccLooFrMin{} to \ccLooFrMax{} points for Planned.
Selected minus evenly spaced frames stays between \ccLooPickMin{} and \ccLooPickMax{} points for Planned, and every interval includes zero.
Planned leads Direct by \ccLooPDMin{} to \ccLooPDMax{} points with every interval above zero; the lead is smallest without Qwen3-Omni (\ccLooPDOmni{} points \ccLooPDOmniCI).
Planned also stays ahead of the excerpt with frames, by \ccLooExMin{} to \ccLooExMax{} points, but without Qwen3-Omni that interval includes zero (\ccLooExOmni{} points \ccLooExOmniCI).

\paragraph{Without questions solved from the choices.}
On \ccFailN{} questions, none of the five readers solves the question without context.
Qwen3-Omni minus Qwen3.6 with Direct is \ccBfOGAud{} points \ccBfOGAudCI{} on the Audio and \ccBfOGVis{} \ccBfOGVisCI{} on the Visual questions among them.
Adding the summarizer's frames still improves accuracy in \hdFailPos{} of the 25 pairs with Planned and in \hdFailPosAll{} of the 50 with both methods.
Replacing evenly spaced frames with selected ones changes mean accuracy by \hdFailPick{} points \hdFailPickCI.

\section{Validity Checks}
\label{app:validity}

\begin{table}[t]
\centering\footnotesize\setlength{\tabcolsep}{2.6pt}
\begin{tabular*}{\linewidth}{@{\extracolsep{\fill}}lrrrrr@{}}
\toprule
Questions & Key & Det. & Own summary & Video & V$-$O\\
\midrule
\multicolumn{6}{@{}l}{\emph{Observed evidence mix}}\\
All questions & 638 & 400 & 23.2 [19.3, 27.0] & 21.4 & $-$1.7\\
Key not longest & 459 & 374 & 21.7 [17.4, 25.9] & 20.0 & $-$1.7\\
No-context fail & 317 & 329 & 17.8 [13.2, 22.3] & 17.5 & $-$0.3\\
Neither shortcut & 255 & 309 & 17.3 [12.2, 22.4] & 17.1 & $-$0.2\\
Window route & 126 & 198 & 16.1 [9.0, 23.2] & 12.0 & $-$4.1\\
\midrule
\multicolumn{6}{@{}l}{\emph{Common evidence mix}}\\
All questions & 636 & 393 & 14.5 [8.5, 20.5] & 8.9 & $-$5.6\\
Neither shortcut & 253 & 283 & 4.9 [$-$0.9, 10.7] & $-$3.4 & $-$8.3\\
Window route & 123 & 178 & 19.5 [12.6, 26.2] & 15.2 & $-$4.2\\
\bottomrule
\end{tabular*}
\caption{Key-point minus detail accuracy in points for a model reading its own multimodal Planned summary (with 95\% CI) and for Video QA, averaged over the five models; Key and Det.\ are the numbers of key-point and detail questions, and V$-$O is the Video QA gap minus the own-summary gap (the text gives intervals for the All and common-mix Neither rows). Key not longest: the key is not the uniquely longest option. No-context fail: no reader solves the question without context. Neither shortcut applies both filters. In the lower block each evidence type has the same weight in both groups, its share of the questions in that row; types with fewer than five questions in either group are left out, and Key and Det.\ count the questions used (the window route keeps Audio, Visual-text and Either).}
\label{tab:impcheck}
\end{table}

\paragraph{Shortcuts, evidence mix, and importance.}
Cues in the options are more frequent for key points.
Without context, readers solve \ocBlindKey\% of key-point questions and \ocBlindDetail\% of detail questions, and the key is uniquely longest for \ocLongKey\% and \ocLongDetail\% of them.
The two groups also require different evidence: Mixed questions make up \ocMixedShareDetail\% of details and \ocMixedShareKey\% of key points.
Table~\ref{tab:impcheck} repeats the importance comparison of Section~\ref{sec:analysis} on restricted sets and with a common evidence mix.
The \ocImpRaw-point gap in own-summary accuracy (\ccImpKey\% on key points and \ccImpDet\% on details) narrows to \ocImpNoShortRaw{} points when we remove questions with a shortcut.
It falls to \ocImpStd{} points \ocImpStdCI{} when both groups are weighted to the same evidence mix, and to \ocImpStdNoShort{} points \ocImpStdNoShortCI{} with both adjustments.
With both adjustments the interval of the gap includes zero; these are descriptive comparisons, and a question solved without context can reflect knowledge of the topic as well as a cue in the options.
The loss from removing the video (Video QA minus own summary) differs between key points and details by \ocLossRaw{} points \ocLossRawCI{} as observed, by \ocLossStd{} \ocLossStdCI{} with the common mix, and by \ocLossStdNoShort{} \ocLossStdNoShortCI{} with both adjustments: on questions with the same kinds of evidence, a summary loses less of the key points than of the details.

\paragraph{Abstention and the gain from frames.}
With the prose alone the reader abstains in at least one option order on \ocAbstText\% of the combinations, with selected frames on \ocAbstSel\%, and with evenly spaced frames on \ocAbstUni\%.
Of the \ocGainTotal-point gain, \ocGainAbst{} points are the net change between abstaining and solving and \ocGainAns{} the net change between answering without solving and solving.
Among the Planned combinations a reader stops abstaining on, it solves \ocNewVisText\% for Visual-text and \ocNewVisPic\% for Visual-picture questions, \ocNewAudio\% for Audio, and \ocNewMixed\% for Mixed.
A reader that keeps one uniformly guessed option across both orders would solve 12.5\%.
Newly answered visual questions are thus solved far above that rate, whereas this breakdown alone cannot separate the gains on Audio and Mixed questions from a greater willingness to answer; with the abstention option removed, these gains remain at \vxNzChAudFT{} and \vxNzChMixFT{} points (Appendix~\ref{app:controls}).
Frames also turn abstentions into errors: \ocNewWrong{} of the \ocNewTotal{} newly answered combinations (\ocNewWrongPct\%) are incorrect.

\begin{table*}[t]
\centering\small
\setlength{\tabcolsep}{4.6pt}
\begin{tabular}{@{}ll rrrrr @{\hspace{14pt}}rrrrr@{}}
\toprule
 & & \multicolumn{5}{c}{Audio questions (255)} & \multicolumn{5}{c}{Visual questions (213)}\\
\cmidrule(lr){3-7}\cmidrule(l){8-12}
 & & \multicolumn{3}{c}{Same model answers} & \multicolumn{2}{c}{Five readers} & \multicolumn{3}{c}{Same model answers} & \multicolumn{2}{c}{Five readers}\\
\cmidrule(lr){3-5}\cmidrule(lr){6-7}\cmidrule(lr){8-10}\cmidrule(l){11-12}
Model & In & Video & Direct & Planned & Direct & Planned & Video & Direct & Planned & Direct & Planned\\
\midrule
Qwen3-Omni & AV & 83.9 & 36.5 & 57.3 & 33.3 & 53.4 & 62.0 & 39.9 & 49.3 & 35.5 & 46.3\\
Nemotron-3 & AV & 60.8 & 31.8 & 40.0 & 30.4 & 37.6 & 58.2 & 33.3 & 34.3 & 32.4 & 35.3\\
\textit{Mean} & AV & 72.4 & 34.1 & 48.6 & 31.9 & 45.5 & 60.1 & 36.6 & 41.8 & 33.9 & 40.8\\
\midrule
Qwen3.6 & V & 26.7 & 16.1 & 16.5 & 16.0 & 15.8 & 79.3 & 57.7 & 53.5 & 54.0 & 53.5\\
Gemma-4 & V & 13.7 & 9.4 & 11.0 & 14.3 & 15.3 & 87.3 & 58.7 & 59.6 & 55.5 & 56.8\\
EXAONE-4.5 & V & 7.8 & 7.1 & 9.8 & 8.5 & 10.4 & 19.2 & 21.6 & 30.5 & 27.4 & 38.4\\
\textit{Mean} & V & 16.1 & 10.8 & 12.4 & 12.9 & 13.8 & 62.0 & 46.0 & 47.9 & 45.6 & 49.6\\
\bottomrule
\end{tabular}
\caption{Accuracy (\%) on questions whose answer is only said (Audio) or only shown (Visual). \emph{Same model answers}: the model answers from the sampled video, or from its own multimodal Direct or Planned summary. \emph{Five readers}: the average over the five readers of its multimodal summaries.}
\label{tab:avloss}
\end{table*}

\paragraph{Video and summary for the same model.}
From the video, Qwen3-Omni solves \vqAllOm\% of all questions, Gemma-4 \vqAllGe\%, Qwen3.6 \vqAllQs\%, Nemotron-3 \vqAllNe\%, and EXAONE-4.5 \vqAllEx\%.
Of the model--question pairs solved from the video, the summary retains \ocRetEither\% \ocRetEitherCI{} for Either questions and \ocRetMixed\% \ocRetMixedCI{} for Mixed questions.
The Mixed estimate rests on \ocMixedVideoPairs{} pairs from \ocMixedVideoQ{} questions.
Video QA is a reference under finite sampling and not an upper bound: a model can also solve from its summary a question that it misses from the video, for instance because a Planned summarizer observes more frames than the 64 of Video QA.
Averaged over the five models, answering from the own Planned summary costs \ccGap{} points against Video QA \ccGapCI.
Four models lose between \ccGapMin{} and \ccGapMax{} points without the video; EXAONE-4.5 solves more questions from its own summary (\lsExaOwn\%) than from the video (\lsExaVid\%).

Table~\ref{tab:avloss} gives the accuracy of each model on Audio and Visual questions.
The AV models lose \lsLossDrAud{} points on Audio and \lsLossDrVis{} on Visual questions with their own Direct summaries, a difference of \lsLossDiffDr{} points \lsLossDiffDrCI; with their own Planned summaries the difference is \lsLossDiffPl{} points \lsLossDiffPlCI.
Of the questions they solve from the video, their own Direct summaries keep \lsKeepDrAudX\% on Audio and \lsKeepDrVisX\% on Visual questions, a difference of \lsKeepDrDiff{} points \lsKeepDrDiffCI, and their own Planned summaries keep \lsKeepAudX\% and \lsKeepVisX\%.
Video QA accuracy on Mixed questions is \ocMixedVideoAV\% for audiovisual models and \ocMixedVideoV\% for vision-only models, and readers solve \ocBlindMixed\% of Mixed questions without context.

\begin{table}[t]
\centering\footnotesize\setlength{\tabcolsep}{3pt}
\begin{tabular*}{\linewidth}{@{\extracolsep{\fill}}lrrrrr@{}}
\toprule
 & \multicolumn{4}{c}{Annotator: needed to answer} & \\
\cmidrule(lr){2-5}
Our label & Speech & Screen & Both & Either & Total\\
\midrule
Audio & \textbf{7} & 0 & 0 & 2 & 9\\
Visual & 2 & \textbf{32} & 0 & 3 & 37\\
Mixed & 0 & 0 & \textbf{0} & 0 & 0\\
Either & 3 & 0 & 1 & \textbf{25} & 29\\
\midrule
Total & 12 & 32 & 1 & 30 & 75\\
\bottomrule
\end{tabular*}
\par\vspace{4pt}
\setlength{\tabcolsep}{1.6pt}
\begin{tabular*}{\linewidth}{@{\extracolsep{\fill}}llrrr@{}}
\toprule
Labels & Needs & $n$ & Frame gain & Omni $-$ Qwen3.6\\
\midrule
Ours & speech & 9 & 0.0 [$-$1.3, 1.3] & 2.2 [$-$35.0, 37.8]\\
Ours & screen & 37 & 13.8 [8.4, 19.9] & $-$14.1 [$-$29.6, 1.8]\\
\midrule
Annot. & speech & 12 & 2.7 [0.3, 6.5] & 0.0 [$-$28.3, 27.3]\\
Annot. & screen & 33 & 15.0 [8.9, 21.8] & $-$12.1 [$-$28.8, 5.0]\\
\midrule
Pooled & speech & 46 & 2.4 [0.8, 4.3] & $-$1.7 [$-$15.0, 11.8]\\
Pooled & screen & 77 & 10.2 [7.0, 14.0] & $-$12.7 [$-$22.4, $-$3.1]\\
\bottomrule
\end{tabular*}
\caption{Audit of evidence labels on the 75 questions with a correct key and a definite judgment of the evidence. Top: our label against the annotator's judgment; Visual pools Visual-text and Visual-picture. Bottom: two contrasts recomputed with our labels, with the annotator's, and with the human labels of this audit and the author's earlier one together (Pooled), in points with 95\% CIs: the gain from selected frames on Planned summaries (25 pairs), and Qwen3-Omni minus Qwen3.6 on multimodal Direct summaries (five readers). Needs speech: Speech only. Needs screen: Screen or Both. Questions marked Either by the labels in use are left out of the bottom block.}
\label{tab:auditcm}
\end{table}

\paragraph{Evidence labels in the audit.}
Table~\ref{tab:auditcm} compares our evidence labels with the annotator's judgment on the \ocCmN{} audited questions with a correct key and a definite judgment of the evidence.
The two agree on \ocNonEitherAgree{} of the \ocNonEitherN{} questions outside the Either label.
Cohen's $\kappa$ is \ocKappaNeed{} for the four evidence categories and \ocKappaImp{} for importance.
The annotator also marked whether the evidence on screen is text or a picture, which matches our split between Visual-text and Visual-picture for \haKindAgree{} of \haKindN{} questions.
With the annotator's labels in place of ours, selected frames add \ocAnnGainScreen{} points \ocAnnGainScreenCI{} on the \ocAnnScreenN{} questions that need the screen and \ocAnnGainSpeech{} points \ocAnnGainSpeechCI{} on the \ocAnnSpeechN{} that need only speech, a difference of \ocAnnGainDiff{} points \ocAnnGainDiffCI; questions that the annotator judges answerable from either channel are left out of this comparison.

\paragraph{Both audits together.}
The two audits share \haAB{} questions, for which we keep the author's judgment, and cover \haM{} in total.
With the human labels, the four AV summaries lead the six V summaries by \ocPoolAVSpeech{} points on the \ocPoolSpeechN{} questions that need only speech \ocPoolAVSpeechCI, and the difference is \ocPoolAVScreen{} points on the \ocPoolScreenN{} that need the screen \ocPoolAVScreenCI.
The audit of Section~\ref{sec:human} alone has \ocAnnSpeechN{} speech-only questions and gives \ocAnnAVSpeech{} points \ocAnnAVSpeechCI{} on them.
On Direct summaries alone, Qwen3-Omni minus Qwen3.6 is \ocPoolPairSpeech{} points \ocPoolPairSpeechCI{} on the speech-only questions, of which \ocPoolSpeechEither{} carry our label Either, and \ocPoolPairScreen{} \ocPoolPairScreenCI{} on those that need the screen.
The \haMFlag{} flagged questions are rarely solved under any input: models solve \ocFlagOwn\% of them from their own summary and \ocFlagVideo\% from the video, against \ocOkOwn\% and \ocOkVideo\% for the other audited questions.
Without them the gain from frames is \ocGainNoFlag{} points.

\paragraph{Other subsets.}
On the \ocAllFailN{} questions that no reader solves without context, selected frames add \ocAFAudio{} points \ocAFAudioCI{} on Audio, \ocAFVisText{} \ocAFVisTextCI{} on Visual-text, \ocAFVisPic{} \ocAFVisPicCI{} on Visual-picture, \ocAFMixed{} \ocAFMixedCI{} on Mixed, and \ocAFEither{} \ocAFEitherCI{} on Either questions.
Summaries from vision-only models score \ocVAudio\% on Audio questions, where readers reach \ocBlindAudio\% without any context, and \ocVAudioAllFail\% on the Audio questions that no reader solves without context.
Without EXAONE-4.5, the mean difference between Video QA and a model's own multimodal Planned summary is \ocGapNoExa{} points \ocGapNoExaCI.

\paragraph{Differences by reader.}
On Direct summaries, all five readers score higher on Qwen3-Omni's summaries for Audio questions and on those of Qwen3.6 for Visual questions, and both intervals of the mean exclude zero.
The same holds on the detail questions alone (\ccOGAudDet{} points \ccOGAudDetCI{} on Audio and \ccOGVisDet{} \ccOGVisDetCI{} on Visual questions).

\section{Controls for Abstention and Evidence}
\label{app:controls}

\begin{table*}[t]\centering\small\setlength{\tabcolsep}{4pt}
\begin{tabular}{@{}lccc@{}}\toprule
Frame slots hold & Acc. & ``Not in summary'' & Acc., forced choice \\
\midrule
nothing (text only) & 33.8 & 42.3 & 41.9 \\
frames of another lecture & 34.8 & 35.5 & -- \\
evenly spaced frames & 38.2 & 28.7 & 44.3 \\
selected frames & 38.3 & 28.3 & 44.5 \\
\bottomrule\end{tabular}
\caption{Planned summaries of all five models read by all five readers (1,038 questions). \emph{Acc.} is accuracy in \% with the ``not in the summary'' option, the next column how often readers choose that option, and the last column accuracy when the option is removed. \emph{Frames of another lecture} fills the same slots with evenly spaced frames from the next lecture in the same language.}\label{tab:v3f_rv_fig}
\end{table*}

\paragraph{Without the abstention option.}
Table~\ref{tab:v3f_rv_fig} tests whether the gain from frames in Section~\ref{sec:which} comes from the option ``not in the summary''.
The five readers read the Planned summaries of the five summarizers again with that option removed.
With the option, readers choose it in \vxWzZJT\% of their responses to the prose alone and in \vxWzZJF\% with selected frames.
Without the option, selected frames still add \vxNzFT{} points over the prose \vxNzFTCI, against \vxWzFT{} with it.
The difference of \vxDiD{} points \vxDiDCI{} is the part of the gain that the option accounts for.
By evidence type, the gain without the option is \vxNzChVpFT{} points \vxNzChVpFTCI{} on Visual-picture, \vxNzChVtFT{} \vxNzChVtFTCI{} on Visual-text, \vxNzChMixFT{} \vxNzChMixFTCI{} on Mixed, \vxNzChEitFT{} \vxNzChEitFTCI{} on Either, and \vxNzChAudFT{} \vxNzChAudFTCI{} on Audio questions.
Selected and evenly spaced frames remain level overall (\vxNzFU{} points \vxNzFUCI), while selected frames lead on Mixed questions (\vxNzChMixFU{} points \vxNzChMixFUCI) and trail on Either questions (\vxNzChEitFU{} \vxNzChEitFUCI), as they do with the option.
EXAONE-4.5 is the only reader whose accuracy without the option is lower with frames than with the prose alone.
Without the option, the ten summaries keep the same order as in Table~\ref{tab:main}.

\paragraph{Frames from another lecture.}
Table~\ref{tab:v3f_rv_fig} also fills the frame slots with evenly spaced frames from the next lecture in the same language.
These frames lower the abstention rate from \vxIrZJT\% to \vxIrZJR\% but raise accuracy by only \vxIrRT{} points \vxIrRTCI, which is \vxIrUR{} points \vxIrURCI{} below the lecture's own evenly spaced frames.
Images alone thus make readers more willing to answer, while most of the gain requires frames from the lecture itself.

\begin{table*}[t]\centering\small\setlength{\tabcolsep}{3pt}
\begin{tabular}{@{}lcccccc@{}}\toprule
Input & Audio & Vis.-text & Vis.-pic. & Mixed & Either & All \\
\midrule
Full transcript (text) & 92.2 & 31.5 & 27.4 & 4.6 & 88.1 & 64.4 \\
Whole video, 64 frames & 38.6 & 64.1 & 41.5 & 12.4 & 63.3 & 48.9 \\
Evidence span, 16 frames & 37.7 & 78.5 & 54.1 & 16.5 & 77.6 & 57.8 \\
\midrule
\multicolumn{7}{@{}l}{\emph{Evidence span, two audiovisual models}} \\
\quad audio only & 77.3 & 14.8 & 14.8 & 4.8 & 78.8 & 53.8 \\
\quad frames only & 18.8 & 82.0 & 57.4 & 13.2 & 72.2 & 51.3 \\
\quad audio and frames & 80.6 & 83.9 & 57.4 & 22.3 & 89.0 & 74.8 \\
\bottomrule\end{tabular}
\caption{QA accuracy (\%) by evidence type for whole-lecture and evidence-span inputs. \emph{Full transcript} is the uncut ASR transcript read as text. The evidence span is the union of the question's annotated speech and screen spans, padded by 15\,s; audiovisual models also receive its audio. The top three rows average all five readers; the bottom rows use Qwen3-Omni and Nemotron-3, with the same instruction as whole-video QA.}\label{tab:v3f_rv_seg}
\end{table*}

\paragraph{The uncut transcript.}
Table~\ref{tab:v3f_rv_seg} adds two reference inputs.
The uncut transcript, read as text, yields \vxFullAsr\%, which is \vxFullVsVideo{} points \vxFullVsVideoCI{} above Video QA with 64 frames.
It solves most Audio and Either questions (\vxFullAsrAud\% and \vxFullAsrEit\%) but few Visual-picture and Mixed questions (\vxFullAsrVp\% and \vxFullAsrMix\%).
Planned summaries reach \vxRetainPlJT\% of its score as prose and \vxRetainPlJF\% with selected frames, and the ASR excerpt \vxRetainAsrJT\% as text.

\paragraph{Video QA on the evidence span.}
For each question, the reader receives sixteen frames from the union of the annotated speech and screen spans, padded by 15 seconds, with the instruction of Video QA; AV models also receive the audio of the span.
Accuracy rises from \vxVidAll\% with the whole video to \vxSegAll\% (\vxSegGain{} points \vxSegGainCI).
\vxSegFlatModels{} show no reliable change; they abstain in \vxSegZQs\% and \vxSegZGe\% of their responses.
Mixed questions remain the lowest, at \vxSegMix\% against \vxVidMix\%, and no model solves \vxNoneSegMix{} of the \vxChMixN{} Mixed questions from the span (\vxNoneVidMix{} from the whole video).

\paragraph{Audio and frames separately.}
The two AV models also answer from the audio of the span alone and from its frames alone.
Their accuracy follows the evidence labels.
Audio questions are solved from the audio (\vxAvAAud\%, against \vxAvVAud\% from the frames) and Visual-text questions from the frames (\vxAvVVt\%, against \vxAvAVt\% from the audio).
Either questions are solved from each channel alone (\vxAvAEit\% and \vxAvVEit\%).
On Mixed questions the combined input scores highest: \vxAvAMix\% from the audio, \vxAvVMix\% from the frames, and \vxAvBMix\% together.
For \vxAvOnlyBothMix{} Mixed questions, at least one of the two models solves the question with both inputs and none solves it from a single one.

\section{Document and Reader Details}
\label{app:inputs}

\begin{table}[t]
\centering\small
\setlength{\tabcolsep}{4pt}
\begin{tabular*}{\columnwidth}{@{\extracolsep{\fill}}lrl@{}}
\toprule
Comparison & Diff. & 95\% CI\\
\midrule
\multicolumn{3}{@{}l}{\emph{AV $-$ V models, Direct}}\\
All questions & \ccGDrAll & \ccGDrAllCI\\
Audio & \ccGDrAud & \ccGDrAudCI\\
Visual & \ccGDrVis & \ccGDrVisCI\\
English lectures & \ccGDrEnAll & \ccGDrEnAllCI\\
Korean lectures & \ccGDrKoAll & \ccGDrKoAllCI\\
\multicolumn{3}{@{}l}{\emph{AV $-$ V models, Planned}}\\
All questions & \ccGPlAll & \ccGPlAllCI\\
Audio & \ccGPlAud & \ccGPlAudCI\\
Visual & \ccGPlVis & \ccGPlVisCI\\
\midrule
\multicolumn{3}{@{}l}{\emph{Qwen3-Omni $-$ Qwen3.6, Direct}}\\
All questions & \ccOGAll & \ccOGAllCI\\
Audio & +\ccOGAud & \ccOGAudCI\\
\multicolumn{3}{@{}l}{\emph{Qwen3.6 $-$ Qwen3-Omni, Direct}}\\
Visual & +\ccOGVis & \ccOGVisCI\\
\midrule
\multicolumn{3}{@{}l}{\emph{Loss on Audio $-$ loss on Visual}}\\
AV models, own Direct & +\lsLossDiffDr & \lsLossDiffDrCI\\
AV models, own Planned & +\lsLossDiffPl & \lsLossDiffPlCI\\
\midrule
\multicolumn{3}{@{}l}{\emph{Planned $-$ Direct}}\\
AV models, Audio & \ccPDAudAv & \ccPDAudAvCI\\
V models, Audio & \ccPDAudV & \ccPDAudVCI\\
All models, all questions & \vfaPDJF & \vfaPDJFCI\\
\midrule
\multicolumn{3}{@{}l}{\emph{Selected $-$ Text}}\\
Planned & \vfPlannedGainFig & \vfPlannedGainFigCI\\
Direct & \vfDirectGainFig & \vfDirectGainFigCI\\
\multicolumn{3}{@{}l}{\emph{Selected $-$ Uniform}}\\
Planned & +\hdPickPl & \vfPlannedGainPickCI\\
Direct & \hdPickDr & \vfDirectGainPickCI\\
\midrule
\multicolumn{3}{@{}l}{\emph{AV $-$ V models, human labels}}\\
Speech needed (\ocPoolSpeechN) & \ocPoolAVSpeech & \ocPoolAVSpeechCI\\
Screen needed (\ocPoolScreenN) & \ocPoolAVScreen & \ocPoolAVScreenCI\\
\bottomrule
\end{tabular*}
\caption{The main comparisons of Sections~\ref{sec:results} and~\ref{sec:analysis}, in percentage points, with 95\% paired bootstrap intervals over lectures. \emph{Loss}: how much accuracy a model loses when it answers from its own summary instead of the video.}
\label{tab:key}
\end{table}
\paragraph{Scoring and intervals.}
Each reader answers a question in a fresh conversation, with greedy decoding, once with the options in forward and once in reversed order.
For question $i$, summarizer $s$, reader $r$, and input $c$, the outcome $Y_{isrc}$ is one if both responses pick the key and zero otherwise.
Accuracy is the mean of $Y$ over questions, each with equal weight, and then over the relevant summarizer--reader pairs: all $5\times 5$ pairs for one writing method, and the five diagonal pairs when each model reads its own summary.
A paired comparison takes differences on the same questions and pairs, computed from unrounded scores.
For the intervals we resample lectures with replacement, keeping all questions, readers, and inputs of a sampled lecture together, and report pointwise 95\% percentile intervals from 5,000 paired bootstrap samples unless stated otherwise.
Comparisons on subgroups of questions are exploratory and unadjusted for multiple comparisons.

\paragraph{Target compliance.}
The English range is 900--1,100 words and the Korean range is 630--770 space-delimited units.
The count includes the sentences that explain a frame and excludes the markers.
Of 3,950 documents, \hdBandIn{} (\hdBandPct\%) fall in range and none exceeds it; \hdOutPl{} Planned and \hdOutDr{} Direct documents are shorter.
Of the short Direct documents, \hdLoopDr{} come from drafts by Qwen3-Omni and Nemotron-3 in which more than half of the sentences repeat an earlier one, \hdLoopDrKo{} of them on Korean lectures; shortening removes the repetition and leaves little text.
We retain those outputs in the reported analysis.
Planned summaries hold \hdFigPl{} frames on average and Direct ones \hdFigDr.
Of all summaries, \hdFigNone{} have no frames and \hdFigSix{} use six; those without frames use the Text result under all three inputs.
In six summaries of two lectures longer than 100 minutes, a timestamp parser omitted the last image, and we evaluate them as delivered.
Under the text condition we remove the bracketed markers while keeping ordinary figure references in the prose.

\paragraph{Image substitution.}
For a document with $k>0$ images, number the 64 evenly sampled video frames from zero.
For slot $j$ starting from zero, the Uniform input takes the frame at the nearest integer to $(j+0.5)64/k-0.5$, using ties to even.
It keeps the existing captions and timestamps in the summary.
This means a timestamp can describe the summarizer's original selection even when the displayed frame comes from another time.
The prose was written for the selected frames, so a replacement frame can disagree with it, while a selected frame partly repeats what it already says.
Direct selects from the 64 frames, whereas Planned may have additional candidates from individual parts.

\paragraph{Reader instructions.}
The prose-only prompt asks the reader to answer using only the summary and to choose Z if the answer is absent.
The prompt for multimodal summaries also names the attached images as available evidence.
The separate no-context test forces a choice among the eight content options.

\paragraph{Response distributions.}
In Video QA, EXAONE-4.5 picks option A in \hdExaA\% of its single responses and abstains in \hdExaZ\%, while no other letter exceeds \hdExaOther\%.
Its low video score therefore partly reflects a response pattern, and we keep the model in all averages.
Readers also differ in how often they abstain from a summary, from \hdAbsMin\% to \hdAbsMax\% with selected frames.

\paragraph{Reader agreement.}
For each reader we compute the accuracy of every input condition before ranking them, assigning the average rank to ties.
The 34 conditions contain ten summaries in each of three presentations and two transcript excerpts in two presentations each.
The minimum pairwise Spearman correlation is \hdSpAll{} over all 34 conditions and \hdSpSel{} for Selected alone.
For self-preference we use the same five Planned documents per lecture for every reader and compare the diagonal score with the scores of the four other readers on that document, adjusting for reader ability as described in the next paragraph.

\paragraph{Reading one's own summary.}
Each reader ranks its own multimodal Planned summary at the same position among the five summarizers as the other four readers do on average.
To separate familiarity from reader ability, we measure how much a reader exceeds the other readers on its own summary and subtract its mean advantage on the other four summarizers' summaries.
This adjusted difference ranges from \hdOwnMin{} to \hdOwnMax{} points, and no interval excludes zero.
On the Direct documents, compared in the same way, only Gemma-4 reads its own summary better (\ccOwnDrGemma{} points \ccOwnDrGemmaCI); the other four differences range from \ccOwnDrRestMin{} to \ccOwnDrRestMax{} points.

\begin{table}[t]
\centering\small
\setlength{\tabcolsep}{4.5pt}
\begin{tabular}{@{}lrrr@{}}
\toprule
Reader input & Size & Share & Acc.\\
\midrule
Video file & 128.7\,MB & 100\% & \textcolor{black!40}{--}\\
Video QA, frames + audio & 60.2\,MB & 47\% & 58.4\\
Video QA, frames & 1.69\,MB & 1.3\% & 42.5\\
Multimodal summary & 118.8\,kB & 0.092\% & 38.3\\
Text summary & 6.9\,kB & 0.0053\% & 33.8\\
\bottomrule
\end{tabular}
\caption{Median input size per lecture, share of the median video file, and mean accuracy (\%). Video QA reads 64 frames; the two AV readers also receive the 16\,kHz mono audio (size as passed to \mbox{Qwen3-Omni}). The first Video QA row averages these two readers and the second the three V readers. Summary rows take the median size over the Planned summaries of five summarizers and average five summarizers and five readers, with the selected frames in the multimodal version.}
\label{tab:compress}
\end{table}

\paragraph{Delivery size.}
Table~\ref{tab:compress} compares the inputs of a reader by size and accuracy.
We sum the UTF-8 bytes of the document and the sizes of the JPEG files at their insertion points.
For Text we count the prose with the markers removed.
In Figure~\ref{fig:cost} each point counts the text given to the reader and the JPEG files of the evenly spaced frames that follow it, taken from the 64 frames of Video QA; the reader, Qwen3.6, receives no audio.
We exclude prompts, options, network encoding, and intermediate summarizer notes.
The storage ratios use the actual file associated with each lecture and contain no adjustment for its codec.
We take the median of per-document ratios, which generally differs from the ratio of medians; the table instead divides the median sizes.
Per lecture, the source file is a median of \hdRatio$\times$ the size of its multimodal Planned summary, with an interquartile range of \hdRatioLo{} to \hdRatioHi$\times$, and the 64 sampled frames are a median of \hdSixtyFour$\times$ the size of that summary for Qwen3.6.
For the same-model video gap, the losses by evidence channel, the importance contrast and the additional contrasts of Appendices~\ref{app:effects} and~\ref{app:validity}, we resample lectures 10,000 times.

\section{Length, Frame Count, Placement, and Screen Text}
\label{app:length}

The main experiments fix the target length and place each frame beside the sentence that introduces it.
Further runs on the same questions vary these choices and add the text on the screen to the transcript.

\paragraph{Requested length.}
On \vnLenLec{} lectures (\vnLenN{} questions) we also request 3,000 words, with the same frame selection and length control (Table~\ref{tab:v3f_lenctl}).
Only \vnReachKeys{} of the ten summaries reach the request, with at least 90\% of their documents within $\pm$10\%; the median delivered length is \vnLenPlWords{} words over all Planned summaries and \vnLenDrWords{} over all Direct ones.
The longer Planned summaries raise accuracy with frames from \vnLenPlJFOne\% to \vnLenPlJFThree\% (\vnLenPlDiff{} points, \vnLenPlDiffCI), and Direct summaries from \vnLenDrJFOne\% to \vnLenDrJFThree\% (\vnLenDrDiff{}, \vnLenDrDiffCI).
Still longer requests do not yield longer summaries: asked for 3,000, 4,000, and 5,000 words, Qwen3-Omni writes a median of \flOmThreeWords{}, \flOmFourWords{}, and \flOmFiveWords{} words, and Qwen3.6 \flQsThreeWords{}, \flQsFourWords{}, and \flQsFiveWords{}.
The gain depends on the delivered length: summaries that end below 1.5 times their 1,000-word version change by \vnRatioAJF{} points (\vnRatioAJFCI), those at 1.5 to 2.2 times gain \vnRatioBJF{} (\vnRatioBJFCI), those at 2.2 to 2.7 times \vnRatioCJF{} (\vnRatioCJFCI), and longer ones \vnRatioDJF{} (\vnRatioDJFCI).
The transcript excerpt of the same length gains more.
At a median of \vnLenAsrWordsThree{} words it covers \vnLenAsrShareThree\% of the transcript (\vnLenAsrShareOne\% at 1,000 words) and reaches \vnLenAsrJUThree\% with frames; the difference from it is \vnLenPlVsAsr{} points for Planned (\vnLenPlVsAsrCI) and \vnLenDrVsAsr{} for Direct summaries (\vnLenDrVsAsrCI).
The comparison of Section~\ref{sec:source} between a summary and an excerpt of equal length therefore depends on the budget: the excerpt gains ground as the budget approaches the length of the transcript.
\begin{table*}[t]\centering\small\setlength{\tabcolsep}{4pt}
\begin{tabular}{@{}llrrrr@{}}\toprule
Summarizer & Mode & \multicolumn{2}{c}{1,000 requested} & \multicolumn{2}{c}{3,000 requested} \\ & & Median & In band (\%) & Median & In band (\%) \\
\midrule
Qwen3-Omni & Planned & 950 & 92 & 2,568 & 47 \\
 & Direct & 926 & 75 & 1,883 & 19 \\
Nemotron-3 & Planned & 944 & 87 & 2,370 & 38 \\
 & Direct & 955 & 77 & 1,319 & 11 \\
Qwen3.6 & Planned & 975 & 99 & 2,925 & 91 \\
 & Direct & 964 & 98 & 2,050 & 22 \\
Gemma-4 & Planned & 942 & 97 & 1,642 & 0 \\
 & Direct & 952 & 91 & 1,116 & 0 \\
EXAONE-4.5 & Planned & 976 & 100 & 2,888 & 98 \\
 & Direct & 953 & 97 & 2,357 & 42 \\
\bottomrule\end{tabular}
\caption{Delivered length on the \vnLenLec{} lectures of the length study. Median words (Korean: words separated by spaces) and the share of summaries within $\pm$10\% of the target (1,000 or 3,000 words; 70\% of that for Korean). Length control shortens long drafts and asks up to three times for longer rewrites of short ones.}\label{tab:v3f_lenctl}
\end{table*}

\paragraph{Frame placement.}
We also compare the multimodal summary with a version in which the same frames are moved to the end.
Appended frames keep their labels (number and time) and order, and the prose keeps no marker, so the two inputs differ only in where each frame sits.
With the frames at the end, Planned summaries score \vnPlacePlJE\% against \vnPlacePlJF\% interleaved (\vnPlacePlIntApp{} points, \vnPlacePlIntAppCI), and Direct summaries \vnPlaceDrJE\% against \vnPlaceDrJF\% (\vnPlaceDrIntApp{}, \vnPlaceDrIntAppCI).
The differences per summary are small, from \vnPlaceModelMin{} to \vnPlaceModelMax{} points.
For these readers, the position of a frame in the document changes accuracy little.

\paragraph{Frame count.}
Table~\ref{tab:v3f_frames} varies the number of evenly spaced frames that follow each text, with Qwen3.6 as the only reader.
More frames help every text, and Planned stays above Direct at every count (\vyDAllPvDUTwelve{} points with twelve frames, \vyDAllPvDUTwelveCI; \vyDAllPvDUSixtyFour{} with all 64, \vyDAllPvDUSixtyFourCI).
The text adds less as the frames increase: Planned summaries lead the same frames alone by \vyDAllPvNoneUThree{} points with three frames, \vyDAllPvNoneUTwelve{} with twelve, and \vyDAllPvNoneUSixtyFour{} with all 64.
Twelve frames alone (\vyFrTwelve\%) already exceed the Planned average read without frames (\vyPlZero\%).
With all 64 frames and no text the reader scores \vyFrSixtyFour\%, against \vyVqAll\% in Video QA on the same frames; the two inputs differ only in the wording of the instruction (\vyFrVqDAll{} points, \vyFrVqDAllCI).
The excerpt gains more from frames than the summaries do (\vyDAllAgainUTwelve{} points with twelve frames, against \vyDAllPgainUTwelve{} for Planned), so the difference between Planned and the excerpt goes from \vyDAllPvAUZero{} points as text to \vyDAllPvAUTwelve{} with twelve frames (\vyDAllPvAUTwelveCI) and \vyDAllPvAUSixtyFour{} with all 64 (\vyDAllPvAUSixtyFourCI).
At 3,000 words, the same difference is \vyDLenPvAThreeUZero{} points as text (\vyDLenPvAThreeUZeroCI) and \vyDLenPvAThreeUTwelve{} with twelve frames (\vyDLenPvAThreeUTwelveCI), while Planned still leads Direct by \vyDLenPvDThreeUTwelve{} (\vyDLenPvDThreeUTwelveCI).
Going from 1,000 to 3,000 words adds \vyDLenPThreevPOneUZero{} points to Planned as text and \vyDLenPThreevPOneUTwelve{} with twelve frames, against \vyDLenAThreevAOneUZero{} and \vyDLenAThreevAOneUTwelve{} for the excerpt.
\begin{table}[t]\centering\small\setlength{\tabcolsep}{5pt}
\begin{tabular}{@{}llrrrrr@{}}\toprule
Text & Words & \multicolumn{5}{c}{Evenly spaced frames} \\ \cmidrule(l){3-7}
 & & 0 & 3 & 6 & 12 & 64 \\
\midrule
\multicolumn{7}{@{}l}{\emph{All 1,038 questions}} \\
Frames only &  & -- & 16.4 & 26.4 & 40.5 & 56.6 \\
ASR excerpt & 1,000 & 27.9 & 35.8 & 42.3 & 49.2 & 62.4 \\
Planned & 1,000 & 33.9 & 40.2 & 44.0 & 49.7 & 61.1 \\
Direct & 1,000 & 29.2 & 36.3 & 40.6 & 47.1 & 58.6 \\
Full transcript & all & 67.1 & 69.3 & 71.7 & 75.0 & 80.1 \\
\midrule
\multicolumn{7}{@{}l}{\emph{259 questions of the length study}} \\
Frames only &  & -- & 17.0 & 24.3 & 37.8 & 49.0 \\
ASR excerpt & 1,000 & 31.7 & 37.5 & 42.1 & 49.0 & 58.3 \\
 & 3,000 & 46.7 & 52.1 & 56.0 & 60.6 & 70.3 \\
Planned & 1,000 & 35.1 & 39.8 & 41.9 & 48.4 & 57.3 \\
 & 3,000 & 42.0 & 45.1 & 47.0 & 51.0 & 57.7 \\
Direct & 1,000 & 29.2 & 34.7 & 37.5 & 45.6 & 55.4 \\
 & 3,000 & 32.7 & 37.5 & 39.8 & 46.0 & 54.9 \\
\bottomrule\end{tabular}
\caption{Accuracy (\%) when evenly spaced frames, taken from the 64 frames of the Video QA input, follow the text (reader Qwen3.6; 0 is text only). Planned and Direct are means over five summarizers; 3,000-word rows use the length study of Appendix~\ref{app:length}. Video QA with all 64 frames scores \vyVqAll\% on all questions and \vyVqLen\% on the length study.}\label{tab:v3f_frames}
\end{table}

\paragraph{Screen text.}
Table~\ref{tab:v3f_ocr} adds the text on the screen to the transcript, again with Qwen3.6 as the only reader.
Qwen3.6 transcribes one frame every 20 seconds, repeated slides are dropped, and the screen lines are merged into the transcript by time.
Uncut, the screen lines raise accuracy from \vyOcrAsrFull\% to \vyOcrFull\% (\vyOcrFullGain{} points, \vyOcrFullGainCI), most on Visual-text questions (\vyOcrChVtAsrFull\% to \vyOcrChVtFull\%).
Cut to the length of the summaries, the screen lines take \vyOcrScreenShare\% of the words and displace speech: Visual-text accuracy changes by \vyOcrChVtGain{} points (\vyOcrChVtGainCI) and Audio accuracy by \vyOcrChAudGain{} (\vyOcrChAudGainCI), so the excerpt stays level overall (\vyOcrExcGain{} points, \vyOcrExcGainCI).
It remains below the Planned prose (\vyOcrExcVsPlText{} points, \vyOcrExcVsPlTextCI) and below Planned summaries with their selected frames (\vyOcrExcVsPlFig{}, \vyOcrExcVsPlFigCI).
\begin{table}[t]\centering\small\setlength{\tabcolsep}{1.8pt}
\begin{tabular}{@{}lrrrrrr@{}}\toprule
Input & All & Aud. & V-text & V-pic. & Mixed & Either \\
\midrule
Full transcript & 67.1 & 96.1 & 33.3 & 22.2 & 3.2 & 92.4 \\
\quad + screen text & 77.0 & 96.1 & 71.0 & 40.7 & 13.5 & 95.1 \\
\midrule
ASR excerpt & 27.9 & 37.6 & 9.1 & 11.1 & 2.6 & 41.6 \\
\quad + screen text & 27.2 & 29.0 & 21.5 & 3.7 & 1.3 & 39.9 \\
\quad + frames & 38.0 & 40.8 & 33.9 & 29.6 & 5.8 & 51.2 \\
\midrule
Planned text & 33.9 & 24.4 & 39.0 & 15.6 & 4.3 & 50.3 \\
\quad + selected frames & 40.8 & 27.4 & 50.3 & 31.9 & 11.6 & 57.1 \\
\bottomrule\end{tabular}
\caption{Adding on-screen text to the transcript (\%, reader Qwen3.6, 1,038 questions). Screen text is read from a frame every 20 seconds, without repeated slides. The excerpts are cut to the length of the summaries; Planned is the mean of five summarizers.}\label{tab:v3f_ocr}
\end{table}

\section{Additional Related Work}
\label{app:related}

\paragraph{Answering from a written record.}
Several studies answer video questions from material written before the questions are known.
\citet{tang2025videosalmonn2} measure the completeness of video captions by letting a language model answer Video-MME questions from the captions alone.
REEL writes a text record in a single pass over the video and answers later questions from that record, with the same model in both steps \citep{liang2026reel}.
Video-EMem encodes each video once into a compact memory of text and images that is reused across queries \citep{chen2026videoemem}.
In our protocol the summarizer and the reader can be different models, and the reader receives the same summary with and without its frames.

\paragraph{Answer formats and graders.}
MMLU-Pro raises the number of options from four to ten to make a multiple-choice benchmark harder and more robust \citep{wang2024mmlupro}.
Converting multiple-choice questions to open-ended ones avoids guessing and option-position effects but relies on a language model to grade the answers \citep{myrzakhan2024openllm}, and such graders vary in how closely they agree with people \citep{thakur2024judges}.
Open-ended video QA benchmarks grade free-form answers against rubrics or lists of atomic facts \citep{kurpath2025longshot,shaar2026movierecapsqa}.
We use eight options, an abstain choice and a fixed answer key, so no model grades the answers.

\paragraph{Models that read their own output.}
Summary metrics built on a generative model can assign higher scores to summaries from the same underlying model \citep{liu2023narcissistic}.
In a crossing of log summarizers and diagnosing models, pairs from the same model family showed no advantage over cross-family pairs \citep{qin2026logdxci}.
Appendix~\ref{app:inputs} reports the corresponding comparison for our readers.

\paragraph{Questions asked with the video in view.}
Video-MMMU asks questions about lecture videos and uses a language model to mark whether audio may help \citep{hu2025videommmu}.
Multi-turn and streaming benchmarks pose sequences of questions while the model watches the video \citep{pan2025mtvideobench,yang2025svbench,lin2024streamingbench}.

\section{Prompts and Pipeline Details}
\label{app:prompts}

\paragraph{Calls per summary.}
In Planned, the first call skims 32 frames and, if AV, the audio to divide the lecture into parts, and one call per part takes notes.
The parts give Planned more frame observations than the 64 of Direct, so the two methods differ in both workflow and available evidence.
Both methods end with the same three steps.
The summarizer ranks up to eight candidate frames, checks each ranked frame in a separate call that either drops it or records its type, its visible facts and a caption, and writes the document with at most six kept frames.
In Direct the candidates are the 64 input frames, and the writing call again contains those frames and, for audiovisual models, the audio.
In Planned each note-taking call (a ``helper'' in the prompts) nominates up to three of its 16 frames; the nominations are taken in turn across parts, skipping frames within four seconds of one already taken, until 18 candidates are pooled, and the writing call contains the notes and the kept frames.
The ranking call contains the candidate frames without audio, in Planned together with the outline of parts; the facts and caption recorded for each kept frame are passed to the writing call.
A rule-based check then verifies that every kept frame has exactly one marker, on its own line and in time order; if the check fails, one repair call may move or add markers, without changing the frames.
The writer's marker \texttt{[FIG:$k$]} is rewritten as \texttt{[Figure $k$ | m:ss]} in the document.

\paragraph{Length control.}
The notes on the parts are requested for a total of 3,600 words, divided by the duration of the parts, and the document for the target length.
A draft above the band is shortened once by the summarizer with the prompt below; a draft below it is written again with a larger request, up to three times.
A document that is still too long is then shortened part by part.
Each part receives a share of the target: the longest parts are lowered to a common length until the shares sum to the target.
The model that wrote the draft then shortens every part above its share with the second prompt below, in up to three attempts, while headings, frames, and the sentences that introduce frames stay as they are.
Only if the document is still above the band are sentences removed from the ends of its parts, which happens in 4 of the 3,950 summaries.
The part-by-part shortening applies to \hdCondPl\% of the Planned and \hdCondDr\% of the Direct summaries at the 1,000-word target.
Table~\ref{tab:lenrule} compares it with cutting the same drafts by rule, which keeps the first sentence of each part and the sentences that introduce frames and removes the rest from the end.
Cutting costs the most where the most drafts are over the limit, since it deletes what a part says last whatever its importance.
\begin{table}[t]
\centering\footnotesize
\setlength{\tabcolsep}{3.2pt}
\resizebox{\columnwidth}{!}{\begin{tabular}{@{}llrrrl@{}}
\toprule
Model & Mode & Over (\%) & Cut & Rewritten & Difference\\
\midrule
Qwen3-Omni & Direct & 64 & 36.5 & 37.9 & $+$1.4 [0.5, 2.4]\\
 & Planned & 87 & 39.9 & 47.8 & $+$7.9 [6.0, 9.8]\\
\addlinespace[1.5pt]
Nemotron-3 & Direct & 49 & 30.3 & 31.4 & $+$1.1 [0.2, 2.1]\\
 & Planned & 74 & 31.6 & 35.1 & $+$3.5 [1.9, 5.2]\\
\addlinespace[1.5pt]
Qwen3.6 & Direct & 37 & 40.0 & 40.8 & $+$0.8 [$-$0.1, 1.6]\\
 & Planned & 83 & 35.4 & 39.1 & $+$3.7 [2.0, 5.5]\\
\addlinespace[1.5pt]
Gemma-4 & Direct & 13 & 41.5 & 41.6 & $+$0.2 [$-$0.3, 0.7]\\
 & Planned & 21 & 42.1 & 42.3 & $+$0.2 [$-$0.3, 0.6]\\
\addlinespace[1.5pt]
EXAONE-4.5 & Direct & 33 & 21.6 & 22.0 & $+$0.3 [$-$0.1, 0.8]\\
 & Planned & 69 & 25.6 & 27.2 & $+$1.6 [0.7, 2.6]\\
\midrule
All five & Direct & 39 & 34.0 & 34.7 & $+$0.8 [0.4, 1.1]\\
 & Planned & 67 & 34.9 & 38.3 & $+$3.4 [2.7, 4.1]\\
\bottomrule
\end{tabular}}
\caption{Two ways to bring an overlong draft to the target length: sentences cut by rule, or each section shortened by the model that wrote it. \emph{Over} is the share of summaries still above 110\% of the target after one request to shorten, and the two versions differ only in these. Accuracy (\%) averages the five readers on all 1,038 questions with selected frames, with 95\% lecture-bootstrap intervals. Planned minus Direct is $+$0.9 [$-$0.3, 2.2] points with cutting and $+$3.6 [2.4, 4.7] with rewriting.}
\label{tab:lenrule}
\end{table}

\paragraph{Decoding and media.}
Summaries are sampled at temperature 0.2 and answers are decoded at temperature 0, with reasoning modes disabled.
We read the first option letter of a reply; a reply without a letter is asked again with the prefix \texttt{Answer:}.
Frames are JPEG images 640 pixels wide, and audio is 16\,kHz mono.
Nemotron-3 receives the audio in 20-minute clips.
For Qwen3-Omni no input loses its audio entirely; on lectures over 40 minutes (\vlOmniOverForty{} of \vlOmniLec) the audio is shortened to evenly spaced five-minute windows when the input does not fit a context of 64k tokens, in \vlOmniDirRed{} Direct calls (\vlOmniDirRedPct\% of lectures, a median of \vlOmniDirKeepPct\% of the windows kept), \vlOmniPlanRed{} Planned skims (\vlOmniPlanRedPct\%), and \vlOmniVqRed{} Video QA inputs (\vlOmniVqRedPct\%).
Square brackets mark parts that depend on the model or the condition, and angle brackets mark inserted content.

\begin{table*}[t]
\centering\small
\setlength{\tabcolsep}{8pt}
\begin{tabular}{@{}lrr@{}}
\toprule
Comparison & All summaries & Without copies\\
\midrule
Selected $-$ Text above zero & 50 of 50 & 50 of 50\\
Selected $-$ Uniform & $-$0.1 [$-$0.7, +0.5] & 0.0 [$-$0.6, +0.6]\\
Omni $-$ Qwen3.6, all & $-$2.8 [$-$5.9, +0.3] & $-$1.4 [$-$4.8, +2.0]\\
Omni $-$ Qwen3.6, Audio & +17.3 [+11.9, +22.7] & +18.8 [+12.8, +24.8]\\
Omni $-$ Qwen3.6, Visual & $-$18.5 [$-$25.2, $-$12.0] & $-$14.1 [$-$21.5, $-$6.9]\\
Planned $-$ Direct, AV, Audio & +13.6 [+9.4, +18.2] & +19.1 [+12.3, +26.1]\\
Above / below the excerpt & 6 / 2 & 6 / 2\\
Prose above the excerpt, Visual / Audio & 10 / 1 & 10 / 1\\
\midrule
\multicolumn{3}{@{}l}{\emph{Intervals that change side}}\\
Nemotron-3, Planned $-$ Direct & +3.7 [+1.0, +6.3] & +3.4 [$-$2.8, +10.0]\\
Planned $-$ excerpt, under 20 min & $-$6.3 [$-$12.8, $-$0.2] & $-$5.5 [$-$11.6, +0.3]\\
Planned $-$ excerpt, 40--60 min & +4.2 [$-$0.7, +8.9] & +5.3 [+0.6, +10.1]\\
\midrule
\multicolumn{3}{@{}l}{\emph{Other comparisons}}\\
Direct prose $-$ excerpt, Audio, AV mean & $-$5.1 [$-$11.1, +0.8] & $-$5.7 [$-$12.4, +1.0]\\
Planned $-$ excerpt & \vfPlannedVsAsr{} \vfPlannedVsAsrCI & +4.5 [+2.0, +7.2]\\
Planned $-$ Direct & \vfaPDJF{} \vfaPDJFCI & +3.0 [+1.8, +4.2]\\
\bottomrule
\end{tabular}
\caption{Main comparisons with all summaries and without the \ccCopyN{} summaries that repeat the example sentence of the prompt (points with 95\% intervals, or counts). Comparisons with the excerpt use frames on both sides unless they say prose. A summary is left out only for its own lecture and summarizer. Selected $-$ Uniform pools Planned and Direct summaries, which Table~\ref{tab:key} reports separately; Omni $-$ Qwen3.6 compares Direct summaries.}
\label{tab:copies}
\end{table*}

\paragraph{Format examples copied from the prompts.}
Our prompts show the expected format with examples, and some models copy them.
The example section in the writing prompt and the example line in the repair prompt describe a figure of a cache that cuts median latency from 42~ms to 8~ms.
Of the 3,950 summaries, \ccCopyN{} repeat this claim in a lecture it does not belong to: \ccCopyNemo{} by Nemotron-3, \ccCopyOmni{} by Qwen3-Omni, and \ccCopyV{} by the three V models together.
Table~\ref{tab:copies} repeats the main comparisons without them.
The findings of Section~\ref{sec:results} hold.
Of the \ccReN{} comparisons behind Sections~\ref{sec:results} and~\ref{sec:analysis} that we recomputed, three change whether their interval includes zero, and the middle block of the table lists them.
On lectures of 20 minutes or longer, Planned still gains \ccCpDurGap{} points on the excerpt relative to shorter ones \ccCpDurGapCI.
The extra loss of the AV models on Audio questions grows to \lsCpLossDr{} points \lsCpLossDrCI{} with Direct and \lsCpLossPl{} \lsCpLossPlCI{} with Planned summaries.

The prompts that nominate and rank frames use \texttt{F07} and \texttt{C07} as example identifiers.
In Direct, which offers 64 candidates, the seventh frame makes up \ccSevDrNemo\% of the selected frames of Nemotron-3 and \ccSevDrExa\% of those of EXAONE-4.5, and it appears in \ccSevDrIn\% of their summaries with frames; for the other three models it makes up at most \ccSevDrRest\%, where an even spread would give 1.6\%.
In Planned, where a helper sees 16 frames, the seventh frame of a part makes up \ccSevPlNemo\%, \ccSevPlExa\%, and at most \ccSevPlRest\%, where an even spread would give 6.3\%.
Without Nemotron-3 and EXAONE-4.5 as summarizers, selected minus uniform is \ccPickRestPl{} points for Planned \ccPickRestPlCI{} and \ccPickRestDr{} for Direct \ccPickRestDrCI.

\paragraph{Media block.}
Every call that shows the lecture uses the same block; audiovisual models also receive the audio.
\begin{quote}\small\ttfamily
Frames (<n>, time order):\newline
[<m:ss>] <frame> ...\newline
[Audio track (in order):\newline
[<m:ss>-<m:ss>] <audio> ...]
\end{quote}
\paragraph{Planned: plan.}
\begin{quote}\small\ttfamily
This is a lecture video (<N> minutes), given as 32 frames sampled evenly in time order [and its audio track | (no audio)] (skim only).\newline
<media block>\newline
You lead a small team that will summarize this lecture. You only skim it now; helpers will watch each part closely.\newline
Split the lecture into 3 to 8 consecutive parts at topic changes, covering 0:00 to <m:ss> with no gaps or overlaps. For each part give start and end (m:ss) and a short focus (at most 12 words) telling the helper what to look and listen for.\newline
Reply with JSON only: \{"parts": [\{"start": "0:00", "end": "m:ss", "focus": "..."\}, ...]\}
\end{quote}
\paragraph{Planned: helper notes for one part.}
\begin{quote}\small\ttfamily
You are watching part <k> of <n> of a lecture (<m:ss> to <m:ss>), given as 16 frames sampled evenly in time order [and its audio track | (no audio)]. Focus: <focus from the plan>.\newline
Write thorough, specific study notes for a reader who will not watch the video: keep every important argument, name, number, definition, formula, code detail, example, and readable on-screen text. About <words for this part> words. Write everything in <Korean|English>.\newline
\newline
After your notes, end with a block starting with the exact header line:\newline
KEY\_VISUALS:\newline
List 0 to 3 frames (using their exact IDs F01..F16 shown above the frames) that contain high-value visual evidence helping a reader understand this part: legible diagrams, architectures, charts, plots, tables, code listings, equations, hardware/UI demonstrations, or dense technical slides.\newline
Use this exact line format:\newline
F07 | diagram | architecture showing client, proxy cache, and database flow\newline
Rules for KEY\_VISUALS:\newline
- NEVER nominate opening title slides, speaker-only or audience shots, blank screens, closing Thank You / Q\&A slides, sponsor/credit slides, or license screens.\newline
- Skip near-duplicate frames; if a slide builds incrementally, nominate only the most complete frame.\newline
- If this part has NO qualifying high-value visual frame, output exactly:\newline
KEY\_VISUALS:\newline
NONE
\end{quote}
\paragraph{Frame selection (both methods).}
\begin{quote}\small\ttfamily
You are selecting the best teaching figures for a multimodal summary of a <N>-minute lecture BEFORE writing the summary.\newline
Below are <n> candidate frames labelled C01..C<n> in time order [alongside the lecture section outline].\newline
\newline
Rank up to 8 visually distinct, highest-value teaching figures (best first) from C01..C<n>.\newline
Selection priorities:\newline
1. STRONGLY PREFER legible diagrams, system architectures, charts/graphs with data, tables with numbers, code listings, mathematical equations, hardware/UI demonstrations, and information-dense technical slides.\newline
2. STRICTLY SKIP speaker-only or audience shots, plain opening title slides, closing Thank You / Q\&A slides, sponsor/credit/license screens, and blurry or blank frames.\newline
3. AVOID near-duplicates: if multiple frames show the same slide or incremental build, even if the speaker revisits an earlier slide minutes later, pick ONLY 1 single most complete, legible frame per distinct slide.\newline
4. Spread choices across different topics/times of the lecture whenever strong visuals exist across sections.\newline
\newline
Output one line per chosen frame (best first, up to 8 lines) in this exact format:\newline
C07 | <what concrete visual content it shows, at most 15 words>\newline
Output ONLY those lines and nothing else. If NO candidate frame contains useful readable visual content, reply ONLY: NONE
\end{quote}
\paragraph{Frame check (one call per ranked frame).}
\begin{quote}\small\ttfamily
Inspect this single lecture frame (<id> at [<m:ss>][, section [<m:ss>-<m:ss>] <focus>]) carefully.\newline
First decide whether it should be KEPT or DROPPED as a teaching figure in a lecture summary.\newline
Reply with a single word DROP if this frame is:\newline
- a speaker-only or audience shot with no readable slide/visual,\newline
- a plain opening title slide, closing Thank You / Q\&A slide, sponsor/credits slide, or license card,\newline
- blank, transition, or too blurry to read.\newline
\newline
Otherwise, reply in this EXACT 4-line format:\newline
KEEP\newline
TYPE: <one of: diagram, chart, table, code, equation, demo, slide>\newline
FACTS: <2-4 concise factual observations of strictly visible content: headings, axis labels, exact numbers (check exact row and column), formulas, code identifiers, or diagram relationships. At most 60 words. NEVER guess blurred text or claim anything not literally visible.>\newline
CAPTION: <one crisp sentence (in <Korean|English>) stating what this figure shows and what specific visible detail the reader should look at; at most 30 words.>\newline
\newline
Output ONLY DROP or those 4 lines and nothing else.
\end{quote}
\paragraph{Writing instruction (both methods; shown for English with $k$ kept frames).}
\begin{quote}\small\ttfamily
CRITICAL LANGUAGE RULE: Write the ENTIRE summary in English.\newline
Write a comprehensive, standalone study summary of the WHOLE lecture that a person can read instead of watching it: split it into chronological sections at topic changes, each starting with its time range in brackets (e.g., [2:51-5:33] Section title), followed by the key points of that part. Be thorough and specific: preserve names, numbers, definitions, formulas, code details, arguments, and examples clearly in prose. Total length: about <W> words.\newline
\newline
MANDATORY INLINE FIGURE RULES (you MUST follow every rule exactly):\newline
1. Include ALL <k> finalized figures ([FIG:1], ..., [FIG:<k>]) INLINE inside the summary body at the exact conceptual point in their assigned time section; NEVER collect figures into a list at the end.\newline
2. Right before each marker [FIG:k], write a natural prose sentence referencing "Figure 1".."Figure <k>" that connects the lecture explanation to the figure's verified visible facts and explains why it matters. NEVER write "[FIG:1] shows ..." or use [FIG:k] as a noun inside a sentence.\newline
3. Place each marker [FIG:k] ALONE on its own line immediately after the sentence referencing it.\newline
4. Use EACH marker EXACTLY ONCE, in chronological order 1..<k>. NEVER invent Figure <k+1> or cite any figure number outside 1..<k>.\newline
5. Rely strictly on the verified visible facts when describing numbers/labels in a figure; never invent unreadable values, and NEVER omit key spoken or on-screen facts from prose.\newline
6. Do NOT add a separate 'Figures' or 'List of Figures' section at the end. Do NOT repeat sections; finish cleanly after the last section.\newline
\newline
<one example section with an inline figure>\newline
\newline
CRITICAL LANGUAGE RULE: Write the ENTIRE summary in English.
\end{quote}
\paragraph{Shortening an over-length draft.}
\begin{quote}\small\ttfamily
Below is a lecture summary of <n> words. Shorten it to between <lo> and <hi> words (target <W>). Keep every time-range section header and the chronological order; cut minor details, repetition, and filler, but keep the most important names, numbers, definitions, and arguments. [<rule to keep every figure sentence and marker>] Do not add new content. Keep the same language as the summary. Output only the shortened summary.\newline
\newline
=== SUMMARY (<n> words) ===\newline
<draft>
\end{quote}
\paragraph{Shortening one part.}
\begin{quote}\small\ttfamily
Below is one section of a lecture summary (<n> words). Shorten it to between <lo> and <hi> words. Cut minor details, repetition, and filler, but keep the most important names, numbers, definitions, and arguments. Do not add new content. Write in <language>, the same language as the section. Output only the shortened section as plain text, without a header.\newline
\newline
=== SECTION (<n> words) ===\newline
<section>
\end{quote}
\paragraph{Reader, prose only.}
\begin{quote}\small\ttfamily
Answer a multiple-choice question about a lecture using ONLY the summary below. If it does not contain the answer, choose Z.\newline
\newline
Summary:\newline
<summary without frame markers>\newline
Question: <question>\newline
A. <option> ... H. <option>\newline
Z. Not in the summary\newline
Reply with a single letter (A-H or Z).
\end{quote}
\paragraph{Reader, multimodal summary.}
\begin{quote}\small\ttfamily
Answer a multiple-choice question about a lecture using ONLY the summary and the thumbnail images below. If they do not contain the answer, choose Z.\newline
\newline
Summary:\newline
<summary, each [Figure k | m:ss] marker followed by its frame>\newline
Question: <question>\newline
A. <option> ... H. <option>\newline
Z. Not in the summary\newline
Reply with a single letter (A-H or Z).
\end{quote}
\paragraph{Video QA.}
\begin{quote}\small\ttfamily
Answer a multiple-choice question about a lecture using ONLY the lecture video below (64 frames sampled evenly in time order [and its audio track | (no audio)]). If it does not contain the answer, choose Z.\newline
\newline
Video:\newline
<media block>\newline
Question: <question>\newline
A. <option> ... H. <option>\newline
Z. Not in the video\newline
Reply with a single letter (A-H or Z).
\end{quote}
\paragraph{No-context test.}
\begin{quote}\small\ttfamily
Answer a multiple-choice question about a lecture you have NOT seen. Use only general knowledge and the wording of the question; pick the most likely option.\newline
Question: <question>\newline
A. <option> ... H. <option>\newline
Reply with a single letter (A-H).
\end{quote}

\end{document}